\documentclass[letterpaper]{article} 
\usepackage{aaai2027}  
\usepackage[hyphens]{url}  
\usepackage{graphicx} 
\usepackage{natbib}  
\usepackage{caption} 
\usepackage{algorithm}
\usepackage{algorithmic}

\usepackage{newfloat}
\usepackage{listings}
\DeclareCaptionStyle{ruled}{labelfont=normalfont,labelsep=colon,strut=off} 
\floatstyle{ruled}
\newfloat{listing}{tb}{lst}{}
\floatname{listing}{Listing}

\usepackage{booktabs}

\usepackage{multirow}
\usepackage{tabularx}

\newcolumntype{Y}{>{\centering\arraybackslash}X}

\newcolumntype{L}{>{\raggedright\arraybackslash}X}

\newcolumntype{R}{>{\raggedleft\arraybackslash}X}

\usepackage{bm}
\usepackage{amsmath}

\usepackage{subcaption}

\usepackage{tcolorbox}
\tcbuselibrary{breakable}
\usepackage{xcolor}
\definecolor{lightgreenbg}{HTML}{FFF5F5}
\definecolor{greenbg}{HTML}{F8C8C8}

\title{A Unified Framework for Bank-Level Question Generation\\ via Pedagogical Knowledge Planning}

\author{
    Jian Chen\textsuperscript{\rm 1},
    Yixuan Wang\textsuperscript{\rm 1},
    Hang Zhao\textsuperscript{\rm 1},
    Bo Jiang\textsuperscript{\rm 1},
    Aimin Zhou\textsuperscript{\rm 1,\rm 2},
    Hong Qian\textsuperscript{\rm 1,\rm 2}\thanks{Corresponding author: hqian@cs.ecnu.edu.cn}
}
\affiliations{
    \textsuperscript{\rm 1}Shanghai Institute of AI for Education and School of Computer Science and Technology, East China Normal University, Shanghai 200062, China \\
    \textsuperscript{\rm 2}Shanghai Innovation Institute, Shanghai 200231, China\\
    \{chenjian\_04, yxwang, hzhao\}@stu.ecnu.edu.cn,
    bjiang@deit.ecnu.edu.cn,
    \{amzhou, hqian\}@cs.ecnu.edu.cn 
}

\begin{document}

\maketitle

\begin{abstract}
The rise of large-scale personalized learning has increased the need for question banks that are both scalable and personalized. However, existing automatic generation methods still fall short in bank-level knowledge planning, leading to poor knowledge allocation, limited personalization, and weak scalability across disciplines and bank sizes.
In this work, we propose D2QB (Document-to-Question Bank), a unified framework for personalized question bank generation across diverse disciplines. D2QB simulates expert workflows by first transforming pedagogical requirements into personalized instructional principles. Then, it constructs a Pedagogical Knowledge Graph with importance and relevance annotations and introduces an Importance-Relevance-Diversity (IRD) selection mechanism for intelligent knowledge planning. Finally, a memory-guided question design strategy with a refinement mechanism preserves question diversity and correctness during large-scale generation.
Experiments across four disciplines show that D2QB achieves the highest average rank among compared methods, including both existing frameworks and the LLM-only baseline, on overall knowledge planning, pedagogical alignment, and question quality preservation. D2QB also adapts to varying pedagogical requirements while maintaining stable performance as question bank size and knowledge combination complexity increase. These results indicate that D2QB provides a scalable and reliable framework for automated personalized question bank generation across disciplines. The code and appendix are available at \url{https://github.com/chenjian-aura/D2QB}.
\end{abstract}

\section{Introduction}

\begin{figure}[t]
    \centering
\includegraphics[width=\linewidth]{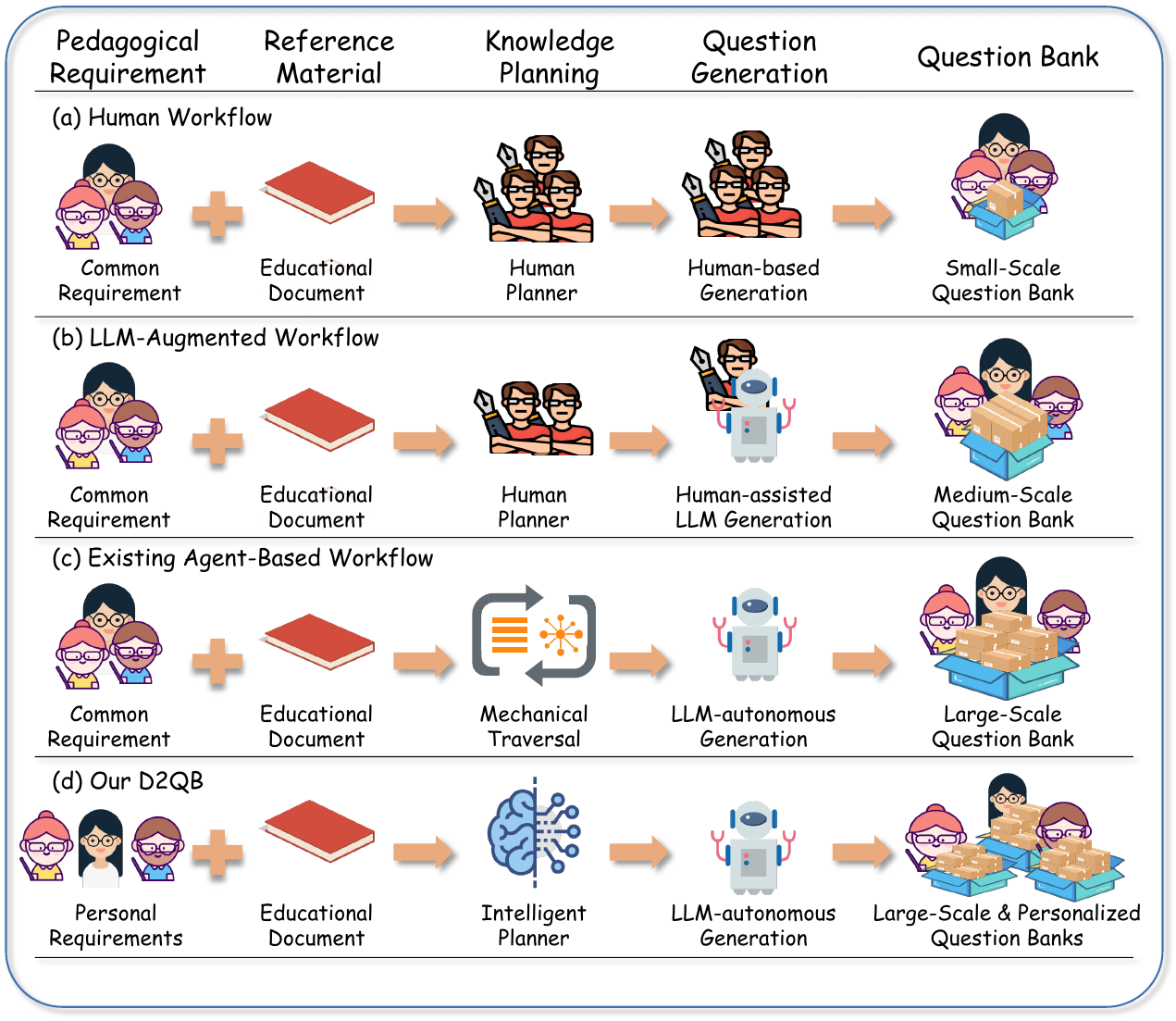}

\caption{Comparison of question bank construction paradigms.
(a) Human experts manually construct small-scale question banks. 
(b) LLM-based approaches reduce human effort in question generation but still require experts to perform knowledge planning. 
(c) Agent frameworks automate large-scale question bank generation but lack intelligent knowledge selection. 
(d) D2QB enables personalized and scalable question bank generation via intelligent pedagogical knowledge planning.}
    
    \label{fig:figure1}
\end{figure}

As personalized learning becomes increasingly widespread, constructing personalized question banks at scale remains a challenging and labor-intensive process \cite{bhutoria2022personalized,bernacki2021systematic,guo2024surveyneuralquestiongeneration,wu2026comprehensiveexplorationpersonalizedlearning}. Traditional question bank construction relies on human experts to analyze educational documents, identify important knowledge points, design diverse question scenarios, and refine generated questions. As shown in Figure~\ref{fig:figure1}, this process can be summarized into two stages: knowledge planning and question generation. The former determines how knowledge points should be allocated according to pedagogical requirements, while the latter generates high-quality questions based on the selected knowledge points. However, such an expert-driven process is time-consuming and difficult to scale across diverse disciplines and pedagogical requirements. Therefore, developing an automated framework for scalable personalized question bank generation across disciplines remains an important research challenge.

Recent advances in large language models (LLMs) have significantly improved automatic question generation \cite{a18030144}. Given carefully designed prompts, LLMs can generate high-quality questions at scale. However, prompt-based approaches still rely on human experts for prompt engineering and knowledge selection \cite{lee2024few,kiyak2024chatgpt,goodfellow2025automcqautomaticallygenerate,mucciaccia-etal-2025-automatic}. Recent multi-agent frameworks further reduce manual effort by introducing planning modules before generation \cite{cheng2025objectives,li-zhang-2024-planning}, but their planning mainly focuses on question formulation rather than bank-level pedagogical knowledge planning.

We argue that \textit{\textbf{truly automated question bank generation requires replacing the entire expert workflow, from pedagogical knowledge planning to question design and refinement, rather than only automating question generation}}. Such a framework should further generalize to diverse disciplines and align the generation process with varying pedagogical requirements.
Therefore, automated question bank generation faces four key challenges:
(1) \textit{\textbf{Effective Knowledge Allocation}}: performing bank-level knowledge planning similar to human experts;
(2) \textit{\textbf{Personalized Generation}}: incorporating diverse pedagogical requirements throughout the generation process;
(3) \textit{\textbf{Scalable Question Generation}}: preserving question diversity and correctness as question bank scales; and
(4) \textit{\textbf{Multi-disciplinary Applicability}}: supporting effective question bank generation in diverse disciplines within a unified framework.

To address these challenges, this paper proposes D2QB (Document-to-Question Bank), a unified framework that decomposes question bank construction into two stages: bank-level knowledge planning and question generation. To enable personalized question bank construction, D2QB first transforms pedagogical requirements into instructional principles to guide both knowledge planning and question generation. It then constructs a Pedagogical Knowledge Graph with personalized importance and relevance annotations and introduces an Importance-Relevance-Diversity (IRD) knowledge selection mechanism for intelligent knowledge planning. Finally, D2QB employs a memory-guided question design strategy together with a refinement mechanism to preserve question diversity and correctness under scalable generation. By integrating personalized knowledge planning with high-quality question generation, D2QB enables scalable personalized question bank construction across diverse disciplines.

Experiments across four disciplines show that D2QB achieves the highest average rank among compared methods, including existing frameworks and the LLM-only baseline, on knowledge planning, pedagogical alignment, and question quality preservation. D2QB further adapts to varying pedagogical requirements and maintains stable performance as question bank size and knowledge combination complexity increase, demonstrating its scalability and effectiveness for personalized question bank generation. Ablation studies verify the contribution of each module, while case studies further illustrate D2QB's ability to perform adaptive knowledge planning under diverse pedagogical requirements.

\begin{figure*}[th]
    \centering
    \includegraphics[width=\linewidth]{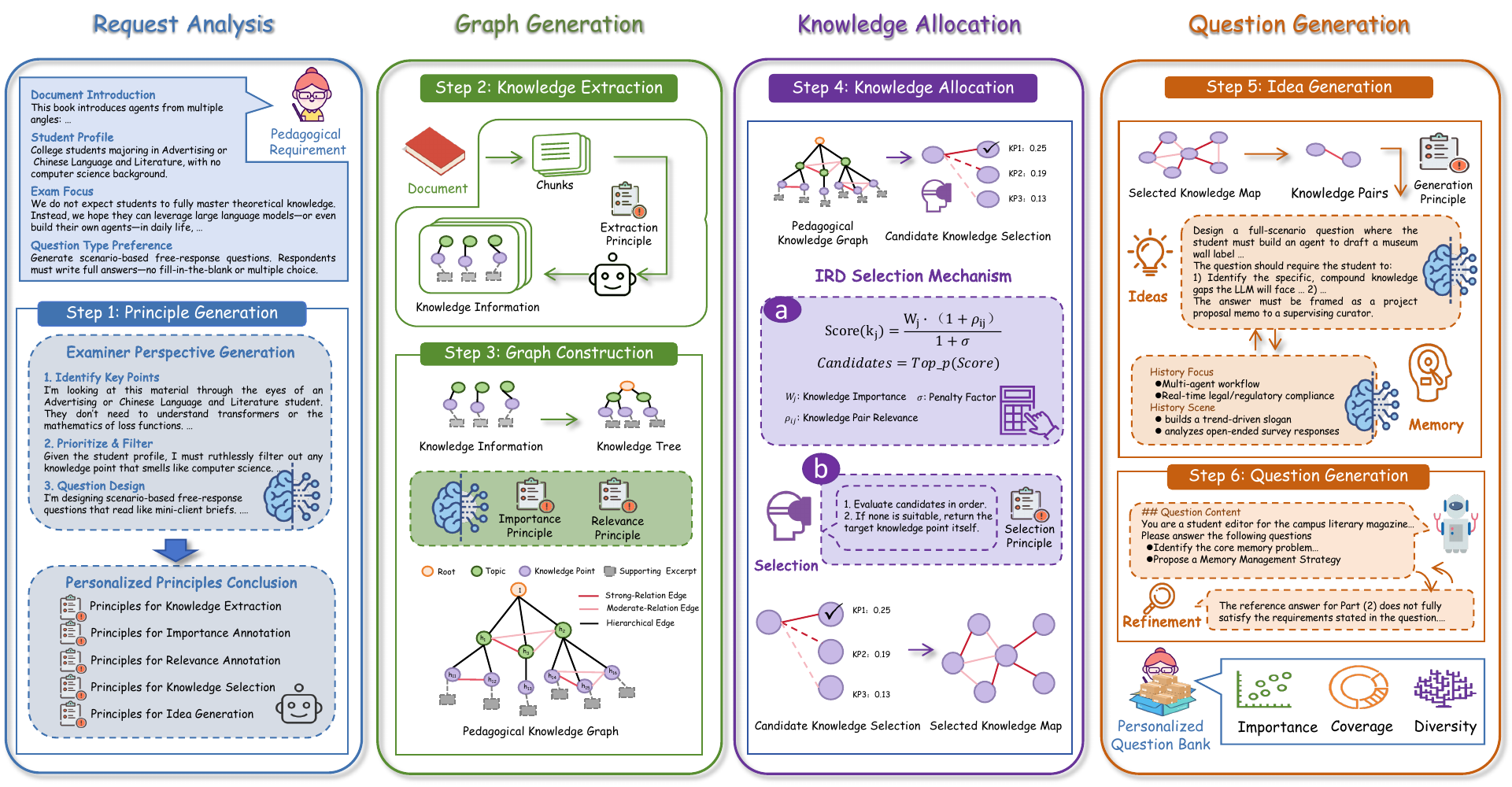}
    \caption{Overview of D2QB. Pedagogical requirements are first transformed into instructional principles for personalized generation. Educational documents are then organized into a Pedagogical Knowledge Graph with importance and relevance annotations for intelligent knowledge planning. Candidate knowledge combinations are selected through the IRD mechanism, followed by memory-guided question design and refinement for scalable, high-quality question generation.}
 \label{fig:figure2}
\end{figure*}

\section{Related Work}

\noindent\textbf{Educational Question Bank Generation.}
Existing automatic question generation (AQG) methods mainly focus on generating individual high-quality questions, whereas personalized education requires scalable and personalized question banks.
Existing approaches remain limited in four aspects. First, for \textit{knowledge allocation}, prompt-based methods rely on human experts to determine assessment knowledge \cite{wang2025exploring,liang-etal-2023-prompting}, while recent multi-agent frameworks automate knowledge selection mainly through retrieval mechanisms like RAG \cite{jia2025eduagentqgmultiagentworkflowframework,yao-etal-2025-mcqg,wang2026gisedu,chen2026pageragevidencegroundedadaptivegraph} and knowledge graphs \cite{noorbakhsh2025savaalscalableconceptdrivenquestion,jia2025eduagentqgmultiagentworkflowframework}, without explicit bank-level pedagogical planning. Second, for \textit{personalization}, existing methods primarily adapt question generation to learner requirements \cite{jia2025eduagentqgmultiagentworkflowframework,lin-etal-2025-persona}, whereas personalized knowledge planning remains largely unexplored. Third, for \textit{scalability}, existing approaches are constrained by LLM context limitations \cite{noorbakhsh2025savaalscalableconceptdrivenquestion} and often struggle to preserve question diversity and correctness as question bank size increases \cite{shahgir-etal-2025-expertgenqa,li-zhang-2024-planning}. Moreover, question generation involving multiple knowledge-point combinations remains underexplored. Finally, for \textit{multi-disciplinary applicability}, existing frameworks are typically designed for specific subjects, lacking a unified framework that generalizes across diverse disciplines.
To address these limitations, we propose D2QB, a unified framework that integrates pedagogical knowledge planning and scalable question generation for personalized question bank construction.

\noindent\textbf{Knowledge Graphs for Personalized Education.}
Knowledge graphs have been widely used to support personalized learning. Existing studies apply knowledge graphs to learner assessment and recommendation, such as cognitive diagnosis and adaptive testing \cite{Wang_Liu_Chen_Huang_Chen_Yin_Huang_Wang_2020,wang2023gmocatgraphenhancedmultiobjectivemethod}. In AQG, knowledge graphs are incorporated to enhance knowledge representations or provide structured knowledge sources for question generation \cite{jia2025eduagentqgmultiagentworkflowframework,wang2026staticquestionbanksdynamic}. Other studies further exploit graph relevance for generating multi-hop questions \cite{Lu_Zhou_Li_Wang_Liu_He_Liu_Zhang_2025}.
With the advancement of LLMs, knowledge graphs can be automatically constructed from educational resources with improved scalability and finer granularity, reducing reliance on costly expert annotation \cite{Lu_Zhou_Li_Wang_Liu_He_Liu_Zhang_2025,amanlou2026knightknowledgegraphdrivenmultiplechoice,chen2025kaqgknowledgegraphenhancedragdifficultycontrolled}. However, existing KG-enhanced question generation methods mainly treat graphs as knowledge sources or structural guidance, without modeling pedagogical factors such as knowledge importance and allocation. D2QB addresses this limitation by introducing a Pedagogical Knowledge Graph and an IRD-based knowledge allocation mechanism for personalized question bank planning at scale.

\section{Preliminaries}
\noindent\textbf{Personalized Question Bank Objectives.}
A high-quality personalized question bank should achieve effective knowledge planning and pedagogical alignment while preserving question diversity and correctness at scale. Effective knowledge planning requires emphasizing important knowledge points, as well as maintaining broad knowledge coverage.

\noindent\textbf{Scenario-based Questions.}
Scenario-based questions provide a scenario for knowledge application while different question formats, such as multiple-choice and short-answer questions, are designed according to specific assessment objectives. Compared with conventional questions, scenario-based questions better evaluate learners' ability and are more difficult to generate \cite{khoramfar2026deepquestionsystematicgenerationrealworld}.

\section{The Proposed D2QB}

\textbf{Overview.}
As illustrated in Figure~\ref{fig:figure2}, D2QB consists of four modules that automate personalized question bank generation by mimicking the workflow of human experts. Firstly, the Requirement Analysis Module derives pedagogical principles from pedagogical requirements to guide subsequent question bank construction. Secondly, the Graph Generation Module analyzes educational documents and constructs a \textit{Pedagogical Knowledge Graph}, capturing expert-like evaluations of knowledge importance and pedagogical relevance. Thirdly, the Knowledge Allocation Module performs bank-level knowledge planning by balancing knowledge importance, relevance, and diversity. Finally, the Question Generation Module generates diverse and reliable questions through memory-guided question design and iterative refinement. Together, these four modules establish an end-to-end pipeline from pedagogical requirement understanding to personalized question bank generation.

\subsection{Requirement Analysis}
Given pedagogical requirements $E$, including document description, student profile, assessment focus, and question type preference, D2QB first generates an examiner-style pedagogical understanding $\bm{U}$. The generated understanding is then distilled into task-specific pedagogical principles for personalized question bank construction:
$
\bm{U}=f_{\mathrm{generate}}(E)
$,
$
\mathcal{P}=f_{\mathrm{extract}}(\bm{U})
$,
where $\mathcal{P}$ denotes the extracted principle set and $f(\cdot)$ represents LLM-based functions. Different pedagogical requirements produce different principle sets, adapting knowledge allocation, question generation and assessment difficulty to personalized educational objectives.

The extracted principles are defined as:
\begin{equation}
\begin{aligned}
\mathcal{P}=\{P_{\mathrm{Ext}},P_{\mathrm{Imp}},P_{\mathrm{Rel}},P_{\mathrm{Sel}},P_{\mathrm{Des}}\}\,.
\end{aligned}
\end{equation}
$P_{\mathrm{Ext}}$ guides knowledge point extraction from educational documents; 
$P_{\mathrm{Imp}}$ determines the importance of knowledge points under specific assessment requirements; 
$P_{\mathrm{Rel}}$ guides the evaluation of relationships among knowledge points; 
$P_{\mathrm{Sel}}$ guides the selection of knowledge point combinations for question generation; and 
$P_{\mathrm{Des}}$ guides the generation of scenario-based question ideas.

\subsection{Pedagogical Knowledge Graph Generation}
\noindent\textbf{Knowledge Point Extraction.}
D2QB extracts structured knowledge points from educational documents for Pedagogical Knowledge Graph construction.
Given an educational document $\mathcal{D}$, D2QB divides it into sequential chunks $\mathcal{D}=\{d_1,d_2,\dots,d_N\}$ and extracts knowledge points guided by $P_{\mathrm{Ext}}$. For each chunk $d_i$, the extracted knowledge records are
$
\mathcal{K}_i=f_{\mathrm{extract}}(d_i,P_{\mathrm{Ext}})
$,
where each knowledge point $k=(t,n,e)$ consists of a topic $t$, a knowledge point name $n$, and a supporting excerpt $e$, and $f_{\mathrm{extract}}(\cdot)$ denotes an LLM-based extraction function. Knowledge points from all chunks are then aggregated into a hierarchical Pedagogical Knowledge Graph, where the root, intermediate, and leaf nodes represent the document, topics, and knowledge points, respectively. This structured representation allows downstream modules to plan over compact knowledge points rather than long documents, reducing LLM context burden while enabling subsequent importance and relevance annotation.

\noindent\textbf{Hierarchical Importance Annotation.}
Directly assessing knowledge point importance with LLMs is challenging due to context limits. D2QB addresses this with a hierarchical annotation strategy for scalable personalized evaluation over a large-scale Pedagogical Knowledge Graph.

Guided by $P_{\mathrm{Imp}}$, importance scores are normalized only among sibling nodes to preserve local relative importance. Each node receives a raw score $r_i\!\in\![1,5]$, which is then normalized within its sibling group. Let $h_i$ denote the hierarchical importance weight, with $h_{\mathrm{root}}=1$. Given $\mathcal{C}(i)$ as the children of node $i$, importance is recursively propagated from the parent node $p(i)$ as
$
h_i
=
h_{p(i)}
\frac{r_i}
{\sum_{j\in\mathcal{C}(p(i))}r_j}
$.

To capture both topic-level and knowledge-point-level importance, the final importance score is defined as
$
I_i=\lambda h_{p(i)}+(1-\lambda)h_i
$,
where $\lambda$ balances the contributions of parent-topic and local knowledge importance. The resulting importance scores provide importance-aware guidance for subsequent knowledge allocation.

\noindent\textbf{Hierarchical Relevance Annotation.}
Existing studies often connect related knowledge points but overlook relationship strength. Pairwise annotation at scale is also difficult. D2QB addresses this with a hierarchical relevance annotation strategy guided by $P_{\mathrm{Rel}}$.

Specifically, sibling nodes are jointly provided to the LLM for relevance assessment. The LLM groups closely related knowledge points and assigns \textit{strong} relevance within each group. Groups sharing higher-level pedagogical concepts are further organized into higher-level groups, where knowledge points across different groups receive \textit{moderate} relevance.
Based on these annotations, D2QB constructs weighted relevance edges between knowledge points. Combined with hierarchical edges between topics and knowledge points, the graph captures both structural and pedagogical relationships. The relevance between two knowledge points is computed as:
$
\rho_{ij}=\exp(-d_{ij})
$,
where $d_{ij}$ denotes the weighted shortest-path distance between knowledge points $i$ and $j$ in the graph.
More details can be found in Appendix A.

\subsection{Knowledge Allocation}

The Pedagogical Knowledge Graph models expert evaluation of importance and relationships from learner profiles. The Allocation Module mimics expert planning by emphasizing important knowledge points with broad coverage, while balancing relevance and diversity for scalable combination. To this end, D2QB introduces an Importance-Relevance-Diversity (IRD) selection mechanism with two stages: (1) scoring candidate KP combinations; (2) selecting final combinations via an LLM-based selector.

\noindent\textbf{Candidate Knowledge Point Scoring.}
Let $\mathcal{K}=\{k_1,\dots,k_N\}$ denote the extracted knowledge point set. Given an anchor knowledge point $k_i$, the selection preference of another knowledge point $k_j$ for joint assessment is defined as:
$
\mathrm{Score}_{ij}
=
I_j \cdot 
\frac{1+\rho_{ij}}
{1+\sigma_j},
$
where $I_j$ and $\rho_{ij}$ denote the pre-computed importance and relevance scores from the Pedagogical Knowledge Graph, and $\sigma_j$ represents the diversity penalty of knowledge point $k_j$. This formulation prioritizes important and relevant knowledge points while avoiding repeatedly selecting overused knowledge points.

To achieve balanced knowledge distribution, the diversity penalty is dynamically updated as:
$
\sigma_j=\frac{n_j}{\hat{n}_j},
$
where
$
\hat{n}_j=B\cdot I_j,
$
and $n_j$ denotes the current number of generated questions involving knowledge point $k_j$. Here, $\hat{n}_j$ represents the expected allocation in the total question budget $B$. When a knowledge point receives more questions than expected, its penalty increases, reducing its subsequent selection probability. This strategy preserves the emphasis on important and relevant knowledge points while preventing excessive concentration on a limited subset of knowledge points.

\noindent\textbf{LLM-based Combination Selection.}
Based on the calculated scores, D2QB first applies top-$p$ candidate filtering to construct a compact candidate pool. An LLM-based selector then determines the final combination of knowledge under the guidance of $P_{\mathrm{Sel}}$. After each selection, the allocation statistics of knowledge points are updated, allowing the diversity penalty $\sigma_j$ to dynamically adjust to prevent over-concentration. By integrating IRD-based scoring with principle-guided LLM selection, D2QB avoids both naive knowledge combination from the graph and mechanical traversal-based selection. The LLM selector further introduces pedagogical reasoning into knowledge combination, enabling more effective and balanced knowledge allocation.

\subsection{Question Generation}

Although IRD enables effective knowledge allocation, generating questions at scale from selected knowledge still requires preserving scenario diversity and generation quality. 

\noindent\textbf{Memory-Guided Question Design.}
D2QB first generates a question idea and then produces the final question based on it. We denote $f_{\mathrm{design}}$ as an LLM-based function. To improve question diversity, D2QB maintains a historical memory $M$ during idea generation, which records previously generated scenarios for knowledge combinations and assessment focuses for individual knowledge points.

Given pedagogical requirements $E$, selected knowledge points $(k_i,k_j)$, and supporting materials ${T}_{ij}=\{e_i,e_j\}$ extracted from the educational document, $P_{\mathrm{Des}}$ guides $f_{\mathrm{design}}$ to generate a question idea:
\begin{equation}
\begin{aligned}
\mathrm{Idea}
=
f_{\mathrm{design}}
(P_{\mathrm{Des}},M,E,k_i,k_j,{T}_{ij})\,,
\end{aligned}
\end{equation}
where $\mathrm{Idea}$ specifies the assessment scenario and question focus. When similar knowledge combinations are encountered, relevant historical records are retrieved from $M$ to avoid repetitive question design.

\noindent\textbf{Refinement-Enhanced Question Generation.}
Given $\mathrm{Idea}$, selected knowledge points $(k_i,k_j)$, supporting materials ${T}_{ij}$, and pedagogical requirements $E$, $f_{\mathrm{question}}$ generates an initial question:
$
Q^{0}
=
f_{\mathrm{question}}
(\mathrm{Idea},k_i,k_j,{T}_{ij},E)
$.
The generated question is then evaluated by the LLM-based critic, which produces refinement feedback:
$
F^{s}
=
f_{\mathrm{critic}}
(Q^{s},k_i,k_j,{T}_{ij},E)
$.
The feedback is incorporated into $f_{\mathrm{question}}$ for iterative refinement:
\begin{equation}
\begin{aligned}
Q^{s+1}
=
f_{\mathrm{question}}
(Q^{s},\mathrm{Idea},k_i,k_j,{T}_{ij},E,F^{s})\,.
\end{aligned}
\end{equation}
The refinement process continues until the generated question satisfies the quality criteria, and the final refined question is denoted as $Q^{*}$. Applying this process to all selected knowledge combinations produces the final question bank:
$
\{Q^{*}_{q}\}_{q=1}^{N_Q},
$
where $N_Q$ denotes the final number of questions in the generated question bank.

\section{Experiments}

\begin{table*}[t]
\centering
\footnotesize
\begin{tabularx}{\linewidth}{Y|l|cYc|c|cYc|Y}
\toprule
\multirow{2}{*}{\textbf{Datasets}} & \multirow{2}{*}{\textbf{Methods}} & \multicolumn{3}{c|}{\textbf{Knowledge Planning}} & \multirow{2}{*}{\textbf{Alignment$\uparrow$}} & \multicolumn{3}{c|}{\textbf{Quality Preservation}} & \multirow{2}{*}{\textbf{Avg Rank$\downarrow$}} \\
\cmidrule(lr){3-5} \cmidrule(lr){7-9}
 &  & \textbf{KCD $\uparrow$} & \textbf{WIC $\uparrow$} & \textbf{Pearson $\uparrow$} & & \textbf{Diversity $\uparrow$} & \textbf{KPCR $\uparrow$} & \textbf{Acc $\uparrow$}&\\
\midrule
\multirow{6}{*}{Math}
& Savaal
& 1.7780\textsuperscript{2} & 0.9228\textsuperscript{2} & 0.2557\textsuperscript{2} & 0.9560\textsuperscript{5} & 0.9056\textsuperscript{2} & 0.8219\textsuperscript{4} & 0.8956\textsuperscript{2} & 2.71 \\
& EduAgentQG
& 1.5333\textsuperscript{3} & 0.7199\textsuperscript{3} & 0.0590\textsuperscript{6} & 0.9482\textsuperscript{6} & \textbf{0.9687}\textsuperscript{1} & 0.7618\textsuperscript{6} & 0.8348\textsuperscript{4} & 4.14 \\
& DeepSeek-4-Pro
& 0.8720\textsuperscript{5} & 0.0796\textsuperscript{6} & 0.0684\textsuperscript{5} & 0.9822\textsuperscript{3} & 0.7593\textsuperscript{5} & 0.7889\textsuperscript{5} & 0.8320\textsuperscript{5} & 4.86 \\
& GPT-5.2
& 0.7229\textsuperscript{6} & 0.1989\textsuperscript{4} & 0.0824\textsuperscript{4} & 0.9852\textsuperscript{2} & 0.6387\textsuperscript{6} & 0.9424\textsuperscript{2} & 0.4699\textsuperscript{6} & 4.29 \\
& Gemini-3.1-Lit
& 1.1184\textsuperscript{4} & 0.1986\textsuperscript{5} & 0.1039\textsuperscript{3} & 0.9798\textsuperscript{4} & 0.8248\textsuperscript{4} & \textbf{0.9922}\textsuperscript{1} & 0.8408\textsuperscript{3} & 3.43 \\
& D2QB
& \textbf{1.8710}\textsuperscript{1} & \textbf{0.9550}\textsuperscript{1} & \textbf{0.4622}\textsuperscript{1} & \textbf{0.9898}\textsuperscript{1} & 0.8968\textsuperscript{3} & 0.8377\textsuperscript{3} & \textbf{0.9156}\textsuperscript{1} & \textbf{1.57} \\
\midrule
\multirow{6}{*}{CS}
& Savaal
& \textbf{1.7580}\textsuperscript{1} & 0.7865\textsuperscript{2} & -0.0691\textsuperscript{5} & 0.8373\textsuperscript{3} & 0.9633\textsuperscript{4} & 0.7425\textsuperscript{5} & 0.8478\textsuperscript{2} & 3.14 \\
& EduAgentQG
& 1.6942\textsuperscript{2} & 0.7320\textsuperscript{3} & -0.0729\textsuperscript{6} & 0.8176\textsuperscript{4} & \textbf{0.9845}\textsuperscript{1} & 0.7417\textsuperscript{6} & 0.8458\textsuperscript{3} & 3.57 \\
& DeepSeek-4-Pro
& 0.9288\textsuperscript{5} & 0.1256\textsuperscript{5} & 0.0002\textsuperscript{2} & 0.7604\textsuperscript{5} & 0.9462\textsuperscript{5} & 0.8920\textsuperscript{2} & 0.4245\textsuperscript{6} & 4.29 \\
& GPT-5.2
& 0.7050\textsuperscript{6} & 0.1392\textsuperscript{4} & -0.0560\textsuperscript{4} & 0.6648\textsuperscript{6} & 0.8589\textsuperscript{6} & 0.8543\textsuperscript{4} & 0.8225\textsuperscript{5} & 5.00 \\
& Gemini-3.1-Lit
& 1.2118\textsuperscript{4} & 0.0245\textsuperscript{6} & -0.0184\textsuperscript{3} & 0.8382\textsuperscript{2} & 0.9702\textsuperscript{3} & \textbf{0.8925}\textsuperscript{1} & 0.8374\textsuperscript{4} & 3.29 \\
& D2QB
& 1.5481\textsuperscript{3} & \textbf{0.8206}\textsuperscript{1} & \textbf{0.8973}\textsuperscript{1} & \textbf{0.8723}\textsuperscript{1} & 0.9829\textsuperscript{2} & 0.8785\textsuperscript{3} & \textbf{0.8583}\textsuperscript{1} & \textbf{1.71} \\
\midrule
\multirow{6}{*}{Medicine}
& Savaal
& \textbf{1.7245}\textsuperscript{1} & 0.8739\textsuperscript{2} & 0.1629\textsuperscript{2} & 0.8867\textsuperscript{5} & 0.8998\textsuperscript{4} & 0.6938\textsuperscript{6} & 0.8933\textsuperscript{4} & 3.43 \\
& EduAgentQG
& 1.6630\textsuperscript{2} & 0.8285\textsuperscript{3} & 0.0242\textsuperscript{4} & 0.8466\textsuperscript{6} & \textbf{0.9674}\textsuperscript{1} & 0.7926\textsuperscript{5} & 0.6159\textsuperscript{6} & 3.86 \\
& DeepSeek-4-Pro
& 1.0509\textsuperscript{5} & 0.2010\textsuperscript{4} & -0.0358\textsuperscript{6} & 0.9376\textsuperscript{2} & 0.8461\textsuperscript{5} & 0.8195\textsuperscript{4} & 0.9019\textsuperscript{3} & 4.14 \\
& GPT-5.2
& 0.7400\textsuperscript{6} & 0.1314\textsuperscript{6} & -0.0032\textsuperscript{5} & 0.9018\textsuperscript{3} & 0.7265\textsuperscript{6} & 0.8973\textsuperscript{2} & 0.9250\textsuperscript{2} & 4.29 \\
& Gemini-3.1-Lit
& 1.3114\textsuperscript{4} & 0.1723\textsuperscript{5} & 0.0904\textsuperscript{3} & 0.8906\textsuperscript{4} & 0.9176\textsuperscript{3} & \textbf{0.9193}\textsuperscript{1} & \textbf{0.9560}\textsuperscript{1} & 3.00 \\
& D2QB
& 1.4759\textsuperscript{3} & \textbf{1.0000}\textsuperscript{1} & \textbf{0.4749}\textsuperscript{1} & \textbf{0.9535}\textsuperscript{1} & 0.9629\textsuperscript{2} & 0.8937\textsuperscript{3} & 0.8892\textsuperscript{5} & \textbf{2.29} \\
\midrule
\multirow{6}{*}{Philosophy}
& Savaal
& \textbf{1.6404}\textsuperscript{1} & 0.8157\textsuperscript{2} & 0.1044\textsuperscript{2} & 0.4815\textsuperscript{6} & \textbf{0.9681}\textsuperscript{1} & 0.6941\textsuperscript{5} & 0.9184\textsuperscript{2} & 2.71 \\
& EduAgentQG
& 1.5926\textsuperscript{3} & 0.7297\textsuperscript{3} & 0.0015\textsuperscript{4} & 0.5831\textsuperscript{4} & 0.9572\textsuperscript{2} & 0.6620\textsuperscript{6} & \textbf{0.9262}\textsuperscript{1} & 3.29 \\
& DeepSeek-4-Pro
& 0.9010\textsuperscript{5} & 0.1386\textsuperscript{4} & 0.0044\textsuperscript{3} & 0.6796\textsuperscript{2} & 0.7529\textsuperscript{6} & 0.8522\textsuperscript{2} & 0.6041\textsuperscript{6} & 4.00 \\
& GPT-5.2
& 0.6913\textsuperscript{6} & 0.0969\textsuperscript{5} & -0.0454\textsuperscript{6} & 0.5105\textsuperscript{5} & 0.8216\textsuperscript{5} & 0.7108\textsuperscript{4} & 0.8624\textsuperscript{3} & 4.86 \\
& Gemini-3.1-Lit
& 1.1548\textsuperscript{4} & 0.0355\textsuperscript{6} & -0.0015\textsuperscript{5} & 0.6023\textsuperscript{3} & 0.9209\textsuperscript{4} & \textbf{0.9011}\textsuperscript{1} & 0.7000\textsuperscript{5} & 4.00 \\
& D2QB
& 1.5974\textsuperscript{2} & \textbf{0.8806}\textsuperscript{1} & \textbf{0.8682}\textsuperscript{1} & \textbf{0.8209}\textsuperscript{1} & 0.9344\textsuperscript{3} & 0.8038\textsuperscript{3} & 0.7941\textsuperscript{4} & \textbf{2.14} \\
\bottomrule
\end{tabularx}
\caption{Performance comparison of different methods on four datasets. D2QB obtains the strongest overall performance on knowledge planning and pedagogical alignment while maintaining question quality. Values in \textbf{bold} indicate the best result per column, and superscripts represent within-dataset rankings.}

\label{tab:Q1result}
\end{table*}

\begin{table}[t]
\centering
\footnotesize
\setlength{\tabcolsep}{4pt}
\begin{tabularx}{\linewidth}{c|c|c|YY}
\toprule
\multirow{2}{*}{\textbf{Data}} & \multirow{2}{*}{\textbf{Setting}} & \multirow{2}{*}{\textbf{Graph Jaccard} $\uparrow$} & \multicolumn{2}{c}{\textbf{Alignment} $\uparrow$} \\
\cmidrule(lr){4-5}
& & & \textbf{Setting 1} & \textbf{Setting 2} \\
\midrule
\multirow{2}{*}{CS}
& Setting 1 & \multirow{2}{*}{0.1429} & \textbf{0.8723} & 0.7005 \\
& Setting 2 & & 0.8158 & \textbf{0.9027} \\
\midrule
\multirow{2}{*}{Philosophy}
& Setting 1 & \multirow{2}{*}{0.2453} & \textbf{0.8209} & 0.6906 \\
& Setting 2 & & 0.5415 & \textbf{0.8044} \\
\bottomrule
\end{tabularx}
\caption{Adaptability of D2QB under shifted pedagogical requirements. Different requirements lead to distinct Pedagogical Knowledge Graphs and question banks with the highest alignment to their corresponding requirements.}
\label{tab:Q2result}
\end{table}

We conduct experiments to answer the following questions.

\noindent\textbf{Q1 (Effectiveness of D2QB):} 
Can D2QB achieve effective knowledge allocation and high-quality question generation across diverse disciplines?

\noindent\textbf{Q2 (Adaptability of D2QB):} 
Can D2QB adapt to shifted pedagogical requirements?

\noindent\textbf{Q3 (Scalability of D2QB):} 
Can D2QB maintain effective knowledge allocation and generation quality under increasing question bank scale or knowledge combination complexity?

\noindent\textbf{Q4 (Contribution of D2QB Modules):} 
How does each module contribute to the effectiveness of D2QB?

\noindent\textbf{Q5 (Personalized Knowledge Planning Case of D2QB):} 
How does D2QB perform expert-like knowledge planning under different pedagogical requirements?

We report the main setup, metrics, and results below, with further details provided in Appendix B--F.

\subsection{Experimental Setup}
\noindent\textbf{Datasets.}
We evaluate D2QB on four open-source textbooks from higher-education disciplines where automatic question generation has received considerable attention \cite{kurdi2020systematic,chan2025automatic,al2024automatic,kiyak2024chatgpt}. Each dataset is paired with expert-designed pedagogical requirements. Specifically, we use \textit{Hands-on AA} \cite{wen2024agents} for computer science (CS) to generate scenario-based practical questions for CS graduate students; \textit{Interactive Linear Algebra} \cite{watson_linalg} for mathematics to generate scenario-based computational and proof questions for undergraduate students; \textit{Emergency Internal Medicine} \cite{zhang2023emergency} for medicine to generate scenario-based multiple-choice questions for senior medical students; and \textit{History of Western Philosophy Volume II} \cite{Russell2004-RUSHOW-9} for philosophy to generate scenario-based short-answer questions for philosophy undergraduates. The documents span 90K--180K tokens, posing considerable long-context challenges for end-to-end question bank generation.

To evaluate adaptability, we modify the learner profiles and assessment objectives of the CS and Philosophy datasets toward humanities and history students, respectively. We select these two disciplines because they naturally support such shifts in learner profiles, whereas comparable cross-profile designs for Mathematics and Medicine would be less representative of real-world educational scenarios.

\noindent\textbf{Compared Methods.}
We select EduAgentQG \cite{jia2025eduagentqgmultiagentworkflowframework}, which uses knowledge graphs for personalized generation, and Savaal \cite{noorbakhsh2025savaalscalableconceptdrivenquestion}, which extracts knowledge points for importance-based generation. Both are adapted for scenario-based generation and originally incorporate RAG.
We compare against only these two baselines because no existing work matches our task setting closely enough to serve as a direct baseline, as noted in Related Work.
We also construct a minimal LLM-only baseline that removes all D2QB modules except the basic generation pipeline. 
For fair comparison, all methods use the same knowledge points extracted by D2QB from each document.

We evaluate GPT-5.2, Gemini-3.1-Flash-Lite, and DeepSeek-V4-Pro with reasoning disabled, as strong reasoning models tend to overthink and produce unstable outputs.

\subsection{Evaluation Metrics}

We evaluate D2QB from the following three perspectives, based on the human-annotated knowledge graphs:

\noindent\textbf{Knowledge Planning.}
We use three metrics. (1) \textit{Knowledge Coverage Density (KCD)} measures both knowledge density and knowledge point combination diversity:
$
\mathrm{KCD}
=
D_{\mathrm{kp}}
\cdot
D_{\mathrm{comb}},
$
where
$
D_{\mathrm{kp}}
=
N_{\mathrm{kp}}/N_Q
$
is the average knowledge-point density per question and
$
D_{\mathrm{comb}}
=
N_{\mathrm{comb}}/N_Q
$
is the diversity of distinct knowledge combinations.
(2) \textit{Weighted Importance Coverage (WIC)} sums the importance scores $I_i$ of all covered knowledge points, where higher values indicate better coverage of important knowledge points.
(3) \textit{Pearson} correlation between $I_i$ and knowledge point occurrence frequency evaluates the consistency between generated knowledge allocation and pedagogical importance.

\noindent\textbf{Pedagogical Alignment.}
We use an expert-constructed rubric to evaluate generated questions across format correctness, difficulty alignment, and requirement alignment, and the final score is averaged across the three aspects.

\noindent\textbf{Question Generation Quality.}
We evaluate (1) \textit{Diversity}, computed as the complement of Self-BLEU; (2) \textit{Knowledge Point Combination Relevance (KPCR)} using the average relevance score of selected combinations; and (3) \textit{Correctness} using an LLM-as-a-judge evaluator that jointly assesses knowledge combination validity and question correctness.

\subsection{Experiment Results}
Below we present the main experimental results. Standard deviations across three independent runs do not exceed 0.005 and are omitted from the tables for brevity.

\noindent\textbf{Effectiveness of D2QB (To Q1).}
Table~\ref{tab:Q1result} compares D2QB with compared methods across four datasets, with each generated question covering at most two knowledge points. D2QB achieves the best balance among knowledge planning, pedagogical alignment, and question quality.

For knowledge allocation, Savaal and EduAgentQG exhibit high KCD but low KPCR, suggesting that RAG-based selection struggles to compose pedagogically meaningful knowledge combinations. This is further evidenced by their high WIC yet low Pearson correlation, indicating poor consistency with pedagogical importance. The LLM-only baseline, while capable of identifying relevant knowledge points, tends to repeatedly sample a narrow subset without systematic coverage planning, as reflected in its low KCD but high KPCR. In contrast, D2QB consistently achieves substantially higher WIC and Pearson correlation across all settings.

D2QB also maintains stable pedagogical alignment across all disciplines, as existing methods perform well on structured domains like Mathematics, Medicine, and CS but degrade on philosophy questions requiring flexible interpretation. This demonstrates D2QB's adaptability in diverse disciplines. For question quality, D2QB achieves competitive Diversity and KPCR scores while substantially improving knowledge coverage, indicating effective bank-level planning. This comes at some cost to correctness, a trade-off we analyze in Appendix F.

\begin{table}[t]
\footnotesize

\begin{minipage}{\linewidth}
\centering
\footnotesize
\setlength{\tabcolsep}{2pt} 
\begin{tabularx}{\linewidth}{l|YYY|c}
\toprule
\multirow{2}{*}{\textbf{Methods}} & \multicolumn{3}{c|}{\textbf{Knowledge Planning}} & \multirow{2}{*}{\textbf{Alignment $\uparrow$}} \\
\cmidrule(lr){2-4}
& \textbf{KCD $\uparrow$} & \textbf{WIC $\uparrow$} & \textbf{Pearson $\uparrow$} & \\
\midrule
w/o Analysis & \underline{1.5236} & 0.3582 & \underline{0.1007} & 0.6738 \\
w/o Allocation & 1.1107 & \underline{0.6554} & 0.0444 & \textbf{0.8331} \\
\midrule
D2QB & \textbf{1.5974} & \textbf{0.8806} & \textbf{0.8682} & \underline{0.8209} \\
\bottomrule
\end{tabularx}
\caption{Ablation of the personalization and knowledge planning modules on pedagogical principle extraction and IRD-based knowledge selection.}
\label{tab:ablation_1}
\end{minipage}

\begin{minipage}{\linewidth}
\centering
\footnotesize
\setlength{\tabcolsep}{1pt}

\begin{tabularx}{\linewidth}{l|c|YY}
\toprule
\multirow{2}{*}{\textbf{Methods}} & \multirow{2}{*}{\textbf{Alignment $\uparrow$}} & \multicolumn{2}{c}{\textbf{Quality Preservation}} \\
\cmidrule(lr){3-4}
& & \textbf{Diversity $\uparrow$} & \textbf{Acc $\uparrow$} \\
\midrule
w/o Memory \& Refinement & 0.8015 & 0.9838 & 0.8122 \\
\quad w/o Memory & \underline{0.8349} & \underline{0.9844} & 0.7956 \\
\quad w/o Refinement & 0.8266 & \textbf{0.9877} & \underline{0.8139} \\
\midrule
D2QB & \textbf{0.8723} & 0.9829 &\textbf{0.8583} \\
\bottomrule
\end{tabularx}

\caption{Ablation of memory-guided question design strategy
and refinement mechanism.}
\label{tab:ablation2}
\end{minipage}
\end{table}

\begin{figure}[t]
\centering

\begin{subfigure}{\columnwidth}
\centering
\includegraphics[width=\linewidth]{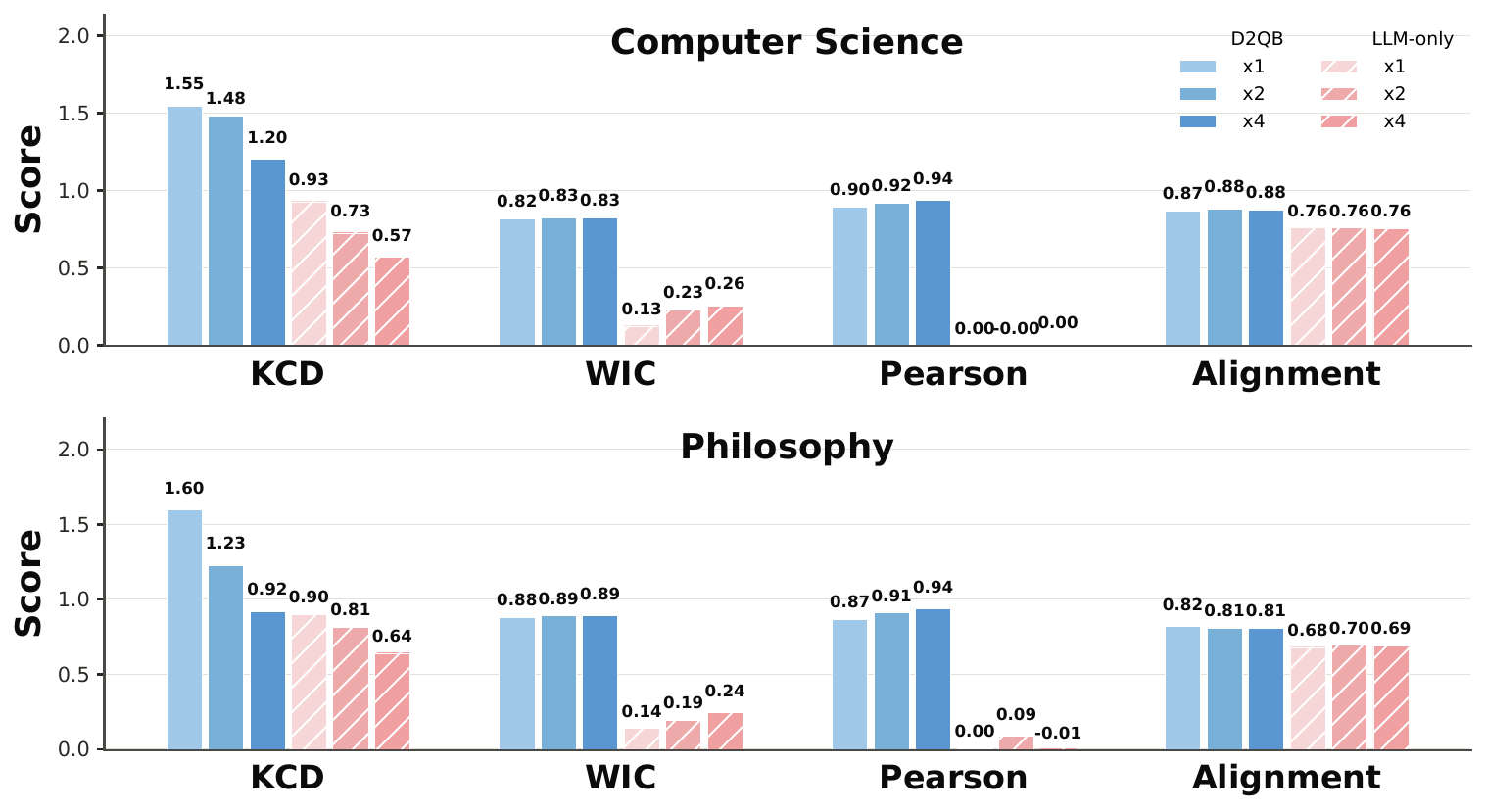}
\caption{Knowledge planning and pedagogical alignment performance as the question bank size increases.}
\label{fig:scale_a}
\end{subfigure}

\begin{subfigure}{\columnwidth}
\centering
\includegraphics[width=\linewidth]{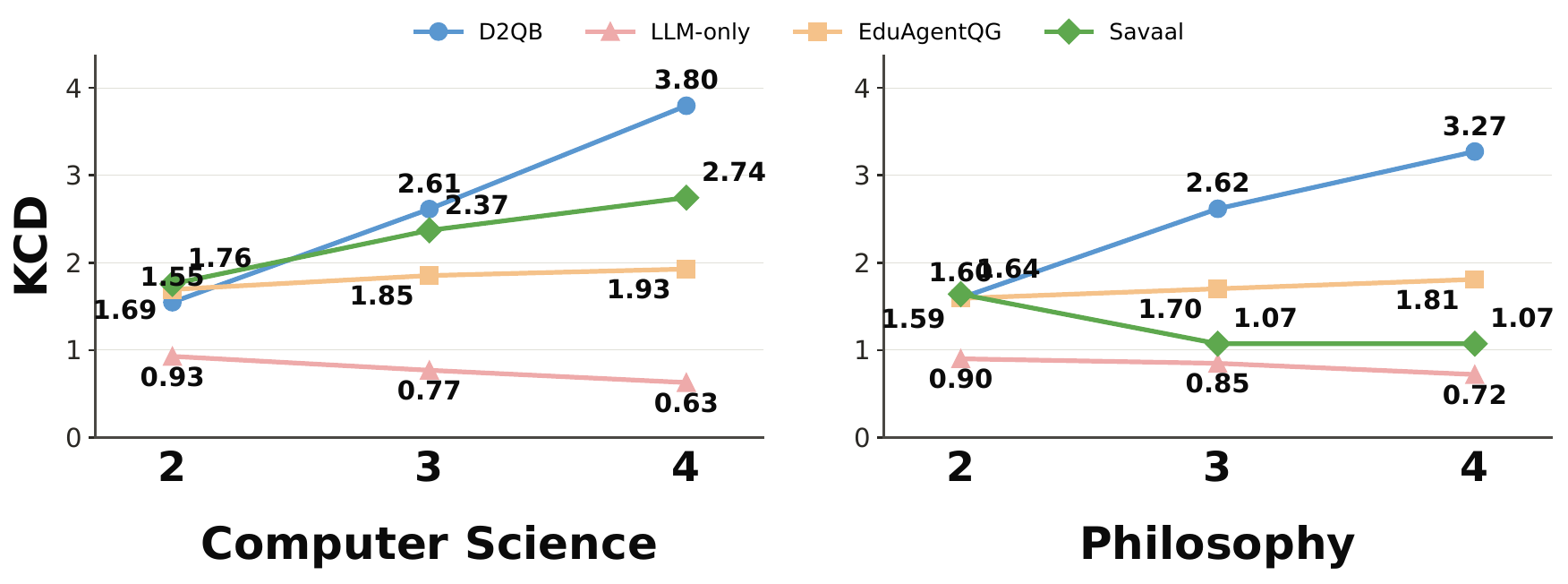}
\caption{Knowledge coverage density under increasing knowledge combination complexity.}
\label{fig:scale_b}
\end{subfigure}

\caption{Scalability evaluation of D2QB under increasing question bank size and knowledge combination complexity.}
\label{fig:scaling_all}
\end{figure}

\noindent\textbf{Adaptability of D2QB (To Q2).}
We modify the pedagogical requirements of the CS and Philosophy datasets to evaluate D2QB's adaptability to varying learner profiles. As shown in Table~\ref{tab:Q2result}, Setting~1 denotes the original requirements, while Setting~2 modifies learner profiles and assessment focuses, described in Section Datasets.
We evaluate adaptability using Graph Jaccard similarity and pedagogical alignment scores. D2QB constructs distinct knowledge graphs and question banks under shifted requirements, achieving the highest alignment within the corresponding settings. The cross-setting alignment further reflects requirement-aware difficulty and focus adaptation.
For CS, Setting 1 targets CS graduate students, while Setting~2 targets humanities students with different practical assessment objectives. Questions generated for humanities students (Setting 2) remain aligned with CS requirements (Setting~1), whereas CS-oriented questions show lower alignment under the humanities setting due to more specialized knowledge requirements. For Philosophy, both settings show low cross-setting alignment, reflecting different knowledge focuses and assessment objectives between philosophy and history.
These results demonstrate that D2QB adapts knowledge planning and question generation to varying pedagogical requirements.

\noindent\textbf{Scalability of D2QB (To Q3).}
We evaluate D2QB scalability from two perspectives. First, we examine question bank size scalability by comparing D2QB with the LLM-only pipeline across datasets, with representative CS and Philosophy results in Figure~\ref{fig:scaling_all}. EduAgentQG and Savaal are excluded, as their retrieval-based designs perform deterministic knowledge allocation for a given bank size, limiting their suitability for flexible planning scalability. Figure~\ref{fig:scaling_all} indicates that D2QB sustains stable knowledge planning and alignment as bank size doubles, unlike the LLM-only pipeline, which shows only marginal WIC gains.
Second, we evaluate scalability in knowledge combination complexity by increasing the number of knowledge points per question from 2 to 4. We focus on CS and Philosophy, where multi-concept integration is common, and exclude Mathematics and Medicine, where complex combinations are less typical. As complexity grows, D2QB steadily enhances KCD while maintaining pedagogical alignment and quality, whereas EduAgentQG, Savaal, and the LLM-only pipeline show flat or falling KCD, revealing their limited capacity for complex knowledge combinations. These results indicate D2QB's scalability to increasing bank scales and knowledge combination complexity.

\noindent\textbf{Module Contribution of D2QB (To Q4).}
We assess each module's contribution through ablation studies. Representative results are presented in Table~\ref{tab:ablation_1} and Table~\ref{tab:ablation2}, and complete results are provided in Appendix E.
Table~\ref{tab:ablation_1} reports the results on Philosophy. Removing the Requirement Analysis Module significantly degrades pedagogical alignment, as inaccurate requirement understanding impairs downstream evaluation and planning, lowering WIC and Pearson correlation. Removing the Knowledge Allocation Module substantially reduces knowledge planning performance, confirming the necessity of the IRD-based selection mechanism for effective bank-level planning.
We further analyze the two components of the generation module on CS in Table~\ref{tab:ablation2}. Removing the memory strategy decreases alignment and diversity, indicating that historical design experiences help generate diverse and requirement-consistent questions. The refinement mechanism further improves the balance among diversity, correctness, and alignment. These results confirm that each component of D2QB contributes uniquely to scalable and high-quality question bank generation.

\noindent\textbf{Case Study of Personalized Knowledge Planning (To Q5).}
We analyze the generated knowledge selection principles $P_{\mathrm{Sel}}$ under Setting~1 and Setting~2 to illustrate how D2QB adapts knowledge planning to different learner profiles. 
Under Setting 1 for CS graduate students, the generated $P_{\mathrm{Sel}}$ requires selected knowledge points to represent ``common debugging challenges, critical implementation choices, or key differentiators between frameworks.''
Under Setting 2 for humanities students, $P_{\mathrm{Sel}}$ adopts a different selection strategy by excluding knowledge points that are ``purely theoretical and cannot be directly translated into a practical, non-coding action.'' This leads D2QB to select knowledge combinations with more accessible application scenarios.
This case demonstrates that D2QB converts varying pedagogical requirements into personalized knowledge planning strategies, enabling adaptive knowledge selection and question difficulty for different learner profiles.

\section{Conclusion}

This paper reframes automated question bank generation as joint knowledge planning and question generation, and proposes D2QB. Through a Pedagogical Knowledge Graph, an IRD-based knowledge selection mechanism, and a memory-guided refinement mechanism, D2QB achieves personalized knowledge allocation and high-quality generation. Experiments confirm its effectiveness in knowledge planning and quality preservation across varied pedagogical requirements and scales. Future work will explore explicit difficulty control and real-world validation for personalized education.

\section*{Acknowledgments}

The authors would like to express our sincere thanks to the anonymous reviewers for their constructive and valuable comments. The algorithms and datasets in this paper do not involve any ethical issues. This work is supported by the National Natural Science Foundation of China (No. 62476091) and Fundamental Research Funds for the Central Universities (Grant No. 2026ECNU-WLJC009).

\bibliography{aaai2027}


\clearpage

\appendix
\setcounter{secnumdepth}{2}
\setcounter{section}{0}

\section*{Appendix}
\section{Details of the Proposed D2QB}
In this section, we present the details of the proposed D2QB.
\subsection{Knowledge Point Extraction}

Given an educational document $\mathcal{D}$, D2QB divides it into sequential chunks $\mathcal{D}=\{d_1,d_2,\dots,d_N\}$ and extracts knowledge points
$
\mathcal{K}_i
$,
where each knowledge point $k=(t,n,e)$ consists of a topic $t$, a knowledge point name $n$, and a supporting excerpt $e$, and $f_{\mathrm{extract}}(\cdot)$ denotes an LLM-based extraction function.

To mitigate potential semantic disruption from chunking, when reading the current page, we also provide the last note from the previous page and instruct the model in the prompt to determine whether the current page is a continuation of the previous chunk. If it is, the model should maintain the same topic and knowledge points, add specific markers and continue extracting. During graph construction, the code then groups the extracted excerpt content of consecutive knowledge points under the same topic.

\begin{tcolorbox}[
    colback=lightgreenbg,
    colbacktitle=greenbg,
    coltitle=black,
    colframe=greenbg,
    title=Knowledge Point Extraction Prompt 
]
\# \textbf{Input Content}

Current Page Content:

\{Content of this page\}

Last knowledge point from the previous page (for page continuation judgment):

\{Last note from the previous page\}

\# \textbf{Mandatory Continuation Rule}

If the current page continues the same unfinished knowledge point from the previous page:

1. Keep the Topic exactly the same as the previous page.

2. Retain the original Subtopic and append "\textbf{(Cont)}" at the end, e.g.:  Application Practice of Role-playing Method (Cont.).

3. Extract the corresponding original text from the current page for Excerpt.
 
\end{tcolorbox}

\subsection{Importance Annotation}

To obtain importance scores for nodes in the Pedagogical Knowledge Graph, D2QB performs hierarchical annotation through recursive local comparisons. Given the hierarchical importance weight $h_i$ with $h_{\mathrm{root}}=1$, the importance is propagated from the parent node $p(i)$ to its children $\mathcal{C}(p(i))$ as:
$
h_i
=
h_{p(i)}
\frac{r_i}
{\sum_{j\in\mathcal{C}(p(i))}r_j}
$,
where $r_i\in[1,5]$ is the raw importance score assigned by the LLM within each sibling group.
The final importance score combines both topic-level and knowledge-point-level importance:
$
I_i=\lambda h_{p(i)}+(1-\lambda)h_i
$,
where $\lambda$ controls the contribution of parent-topic and local knowledge importance.

For each sibling group, the LLM receives the corresponding knowledge points together with the importance annotation principle $P_{\mathrm{Imp}}$ and assigns relative importance scores. The prompt template is shown below.

\begin{tcolorbox}[
    colback=lightgreenbg,
    colbacktitle=greenbg,
    coltitle=black,
    colframe=greenbg,
    title=Importance Annotation Prompt
    ]

\textbf{\# Assessment Rules}

1. Assign an integer importance score ranging from 1 to 5, where 1 indicates the lowest importance and 5 indicates the highest importance.

2. Compare knowledge points within the provided sibling group and assign scores based on their relative pedagogical importance under the given assessment requirements.

\# \textbf{Subject Constraints}

\{Importance Annotation Principle\}

\textbf{\# Output Requirements}

1. Output only valid JSON without additional explanations.

2. Use the original knowledge point text as JSON keys. Do not modify, omit, paraphrase, or simplify the knowledge point descriptions.

3. Strictly follow the required format:

\{"knowledge point text 1": score, "knowledge point text 2": score\}

\end{tcolorbox}

\subsection{Relevance Annotation}

To implement hierarchical relevance annotation, D2QB assigns discrete relevance strengths between knowledge points based on the relationships identified by the LLM. Specifically, knowledge points within the same semantic group are assigned \textit{strong} relevance, while knowledge points from different groups sharing the same higher-level pedagogical concept are assigned \textit{moderate} relevance. These relevance annotations are then used to construct weighted relevance edges in the Pedagogical Knowledge Graph.

The LLM receives sibling knowledge points together with the relevance annotation principle $P_{\mathrm{Rel}}$ and identifies semantic groups and their hierarchical relationships. The prompt template for relevance annotation is shown below.

\begin{tcolorbox}[
    breakable,
    colback=lightgreenbg,
    colbacktitle=greenbg,
    coltitle=black,
    colframe=greenbg,
title=Relevance Annotation Prompt
]

\textbf{\# Clustering \& Correlation Assessment Rules}

1. Build a two-level hierarchical cluster structure: basic clusters and parent clusters.

   - First, group strongly correlated knowledge points into the same basic cluster.
   
   - Then aggregate closely related basic clusters into a higher-level parent cluster.

2. Coverage constraint: Generate at least one valid cluster. All knowledge points must be assigned to exactly one basic cluster, with no omission, duplication, or vacant content.

3. Text retention rule: All knowledge points in the output must retain their original verbatim wording. No modification, abbreviation, rephrasing, or simplification is allowed.

\textbf{\# Output Format}

Strictly follow the nested JSON output format as shown in the example:

[

\quad \{

\quad\quad "Parent Cluster A": \{

\quad\quad\quad "Basic Cluster 1": ["knowledge point 1", "knowledge point 2"],

\quad\quad\quad "Basic Cluster 2": ["knowledge point 3"]

\quad\quad \}

\quad \},

\quad \{

\quad\quad "Parent Cluster B": \{

\quad\quad\quad "Basic Cluster 3": ["knowledge point 4", "knowledge point 5"]

\quad\quad \}

\quad \}

]

\end{tcolorbox}
\suppressfloats[t]

To quantify the relevance between knowledge points, we assign different weights to different types of relationships. Specifically, hierarchical edges between topics and knowledge points are assigned a weight of 0.2, while semantic relationships between subtopics are weighted according to their strength: \textit{strong} relationships receive a weight of 0.1, and \textit{moderate} relationships receive a weight of 0.2. For higher-level relationships, including topic-topic connections and topic-root connections, the corresponding weights are doubled to reflect their broader semantic influence. 

Given the shortest path distance $d_{ij}$ between two knowledge points in the constructed knowledge graph, the final relevance score is computed as:
$
\rho_{ij}=\exp(-d_{ij})
$.
The detailed relevance scores induced by different relationship types between subtopics are summarized in Table~\ref{tab:relevance}.

\begin{table}[t]
\centering

\label{tab:relevance_score}
\begin{tabular}{c|c|c|c}
\toprule
Path & $d_{ij}$ & $\rho_{ij}=e^{-d_{ij}}$ & Numerical Value \\
\midrule
single edge          & 0.1 & $e^{-0.1}$ & 0.9048 \\
single edge          & 0.2 & $e^{-0.2}$ & 0.8187 \\
two edges            & 0.4 & $e^{-0.4}$ & 0.6703 \\
three edges          & 0.6 & $e^{-0.6}$ & 0.5488 \\
three edges          & 0.8 & $e^{-0.8}$ & 0.4493 \\
four edges           & 1.2 & $e^{-1.2}$ & 0.3012 \\
\bottomrule
\end{tabular}

\caption{Relevance scores between subtopics under different weighted distances.}
\label{tab:relevance}
\end{table}

\begin{figure*}[tbp]
    \centering
    \subcaptionbox{Mathematics}{\includegraphics[width=0.48\linewidth, keepaspectratio]{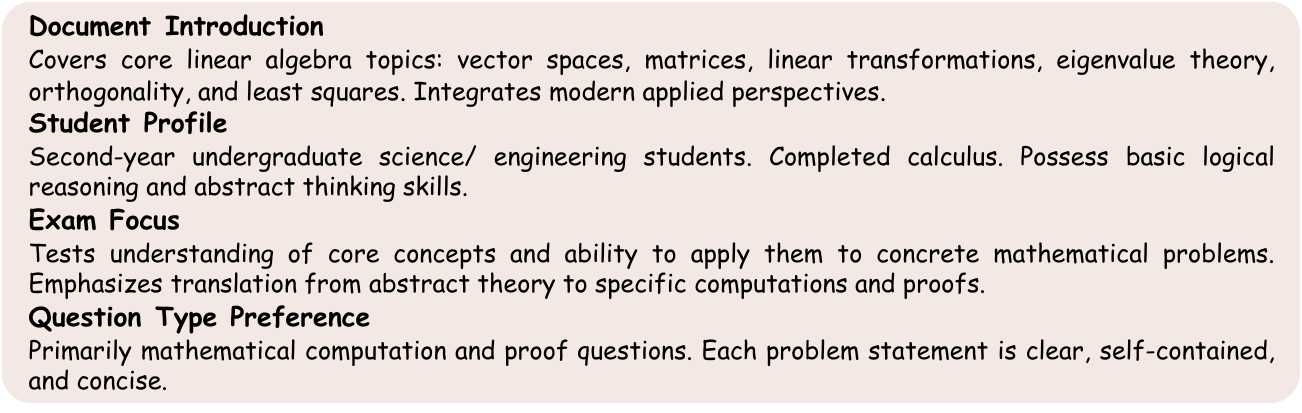}}%
    \hfill
    \subcaptionbox{Computer science}{\includegraphics[width=0.48\linewidth, keepaspectratio]{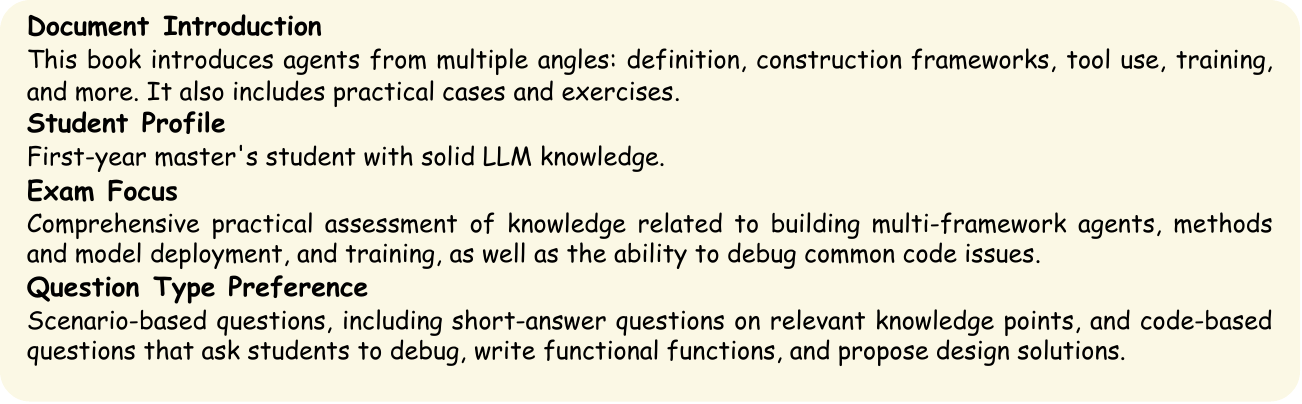}}%

    \subcaptionbox{Philosophy}{\includegraphics[width=0.48\linewidth, keepaspectratio]{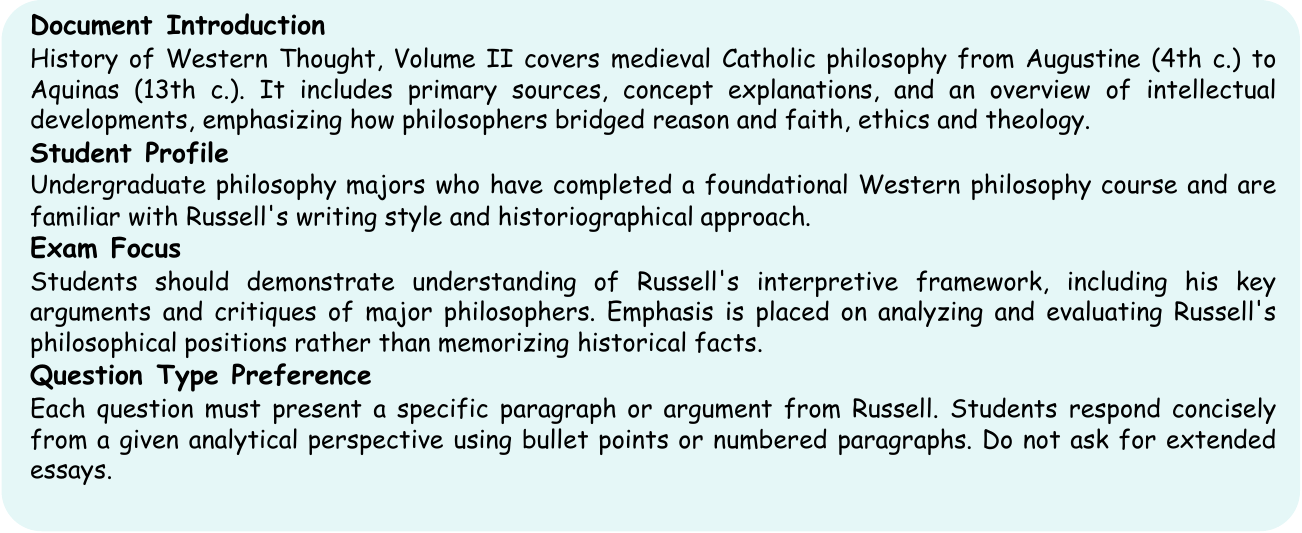}}%
    \hfill
    \subcaptionbox{Medicine}{\includegraphics[width=0.48\linewidth, keepaspectratio]{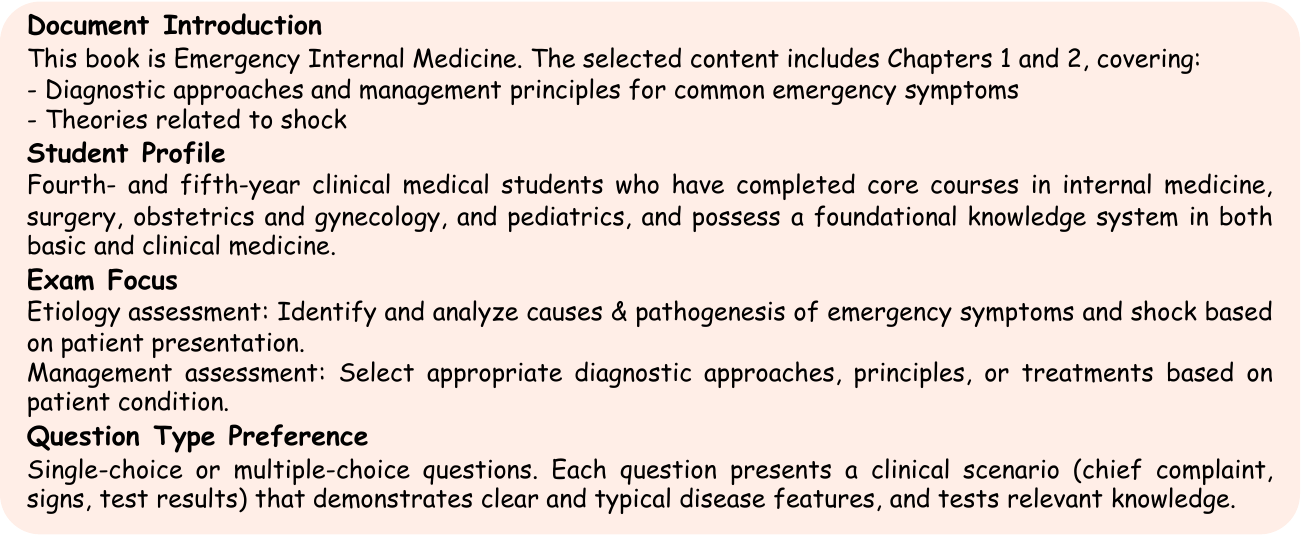}}%
    
    \caption{Pedagogical requirements for four disciplines.}
    \label{fig:pedagogical_requirements}
\end{figure*}

\begin{figure*}[ht]
    \centering
    \subcaptionbox{Shifted pedagogical requirements of computer science}{\includegraphics[width=0.48\linewidth, keepaspectratio]{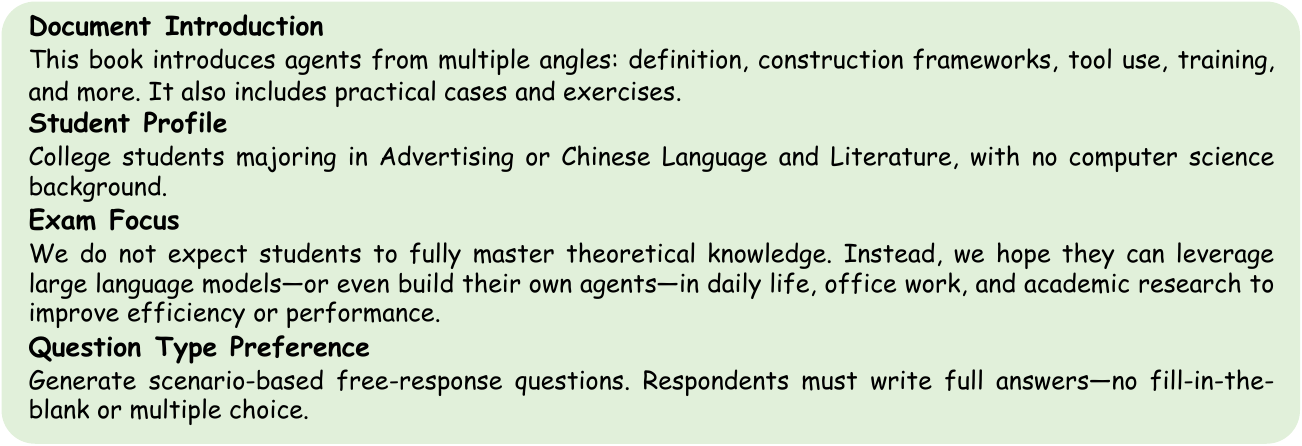}}%
    \hfill
    \subcaptionbox{Shifted pedagogical requirements of philosophy}{\includegraphics[width=0.48\linewidth, keepaspectratio]{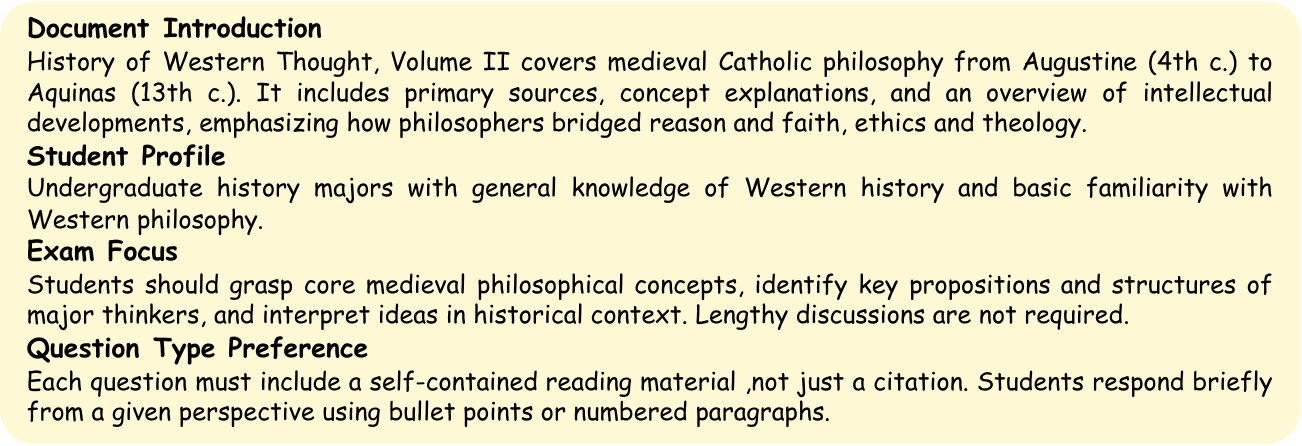}}%

    \caption{Shifted pedagogical requirements for computer science and philosophy.}
    \label{fig:shifted_requirements}
\end{figure*}

\section{Details of Datasets}
In this section, we present the details of the selected textbooks and the pedagogical requirements we constructed.
\subsection{Documents and Pedagogical Requirements}
We select open-source textbooks for four disciplines and invite domain experts to write the pedagogical requirements based on real teaching scenarios, including student profile, exam focus and question type preference.

\noindent\textbf{Mathematics.} For mathematics, we use \textit{Interactive Linear Algebra} by Dan Margalit and Joseph Rabinoff. It is an open-access introductory textbook with browser-based WebGL demos for real-time manipulation of vectors, subspaces and transformations. Released under the GNU Free Documentation License, its full text and interactive resources are freely available and open-sourced on GitHub. Covering standard undergraduate curricula, the textbook provides intuitive geometric insights into matrix operations, and we adopt it as the mathematical textbook for this work.

The pedagogical requirements focus on understanding core linear algebra concepts and applying abstract theory to concrete mathematical problems through computation and proof. The complete pedagogical requirements are shown in Figure~\ref{fig:pedagogical_requirements} (a).

\noindent\textbf{Computer Science.} For computer science, we use \textit{Hands-on AA}. It offers a practice-oriented curriculum on LLM agent concepts and code implementation, targeting technical professionals and researchers. It also serves as a supplemental textbook for university-level "LLM Agents" courses.

The pedagogical requirements focus on comprehensive practical assessment of building multi-framework agents, methods, model deployment and training, as well as the ability to debug common code issues. The complete pedagogical requirements are shown in Figure~\ref{fig:pedagogical_requirements} (b).

\noindent\textbf{Philosophy.} For philosophy, we use \textit{History of Western Philosophy} by Bertrand Russell. It traces western thought from ancient Greece to 20th-century analytic philosophy. We adopt Volume Two, covering medieval Catholic philosophy from Augustine (4th c.) to Aquinas (13th c.). The text includes original excerpts, conceptual explanations and thematic syntheses, emphasizing how philosophers navigated reason, faith, ethics and theology. 

The pedagogical requirements focus on understanding Russell's interpretive framework, including key arguments and critiques of major philosophers, with emphasis on analyzing and evaluating Russell's philosophical positions rather than memorizing historical facts. The complete pedagogical requirements are shown in Figure~\ref{fig:pedagogical_requirements} (c).

\noindent\textbf{Medicine.} For medicine, we use \textit{Emergency Internal Medicine}. It is a specialized training textbook. We adopt its first two chapters, covering diagnostic approaches and management principles for common emergency symptoms and theories related to shock.

The pedagogical requirements focus on identifying and analyzing the causes and pathogenesis of emergency symptoms and shock based on patient presentation and management assessment, including selecting appropriate diagnostic approaches, principles, or treatments according to the patient's condition. The complete pedagogical requirements are shown in Figure~\ref{fig:pedagogical_requirements} (d).

\noindent\textbf{Shifted Pedagogical Requirements.}
To evaluate D2QB's adaptability to varying student profiles, we selected computer science and philosophy as the target disciplines. In our experiments, we switched between student profiles defined by human experts and adjusted the corresponding exam focuses accordingly, aiming to examine whether D2QB can effectively capture and respond to these changes. Mathematics and medicine were excluded from the experimental design because their knowledge structures are relatively independent and modular. Forcing them into combined settings would not only reduce generation accuracy but also fail to reflect realistic assessment scenarios.

For computer science, the student profile shifts to college students majoring in Advertising or Chinese Language and Literature with no computer science background. The pedagogical requirements no longer emphasize theoretical mastery or programming skills. Instead, they focus on enabling students to leverage large language models or build simple agents in daily life, office work, and academic research to improve efficiency and performance. The complete pedagogical requirements are shown in Figure~\ref{fig:shifted_requirements} (a).

For philosophy, the student profile shifts from undergraduate philosophy majors to undergraduate history majors who possess general knowledge of western history and basic familiarity with western philosophy. The pedagogical requirements shift from deep philosophical analysis of Russell's positions to interpreting core medieval philosophical concepts in their historical context and identifying the key propositions and structures of major thinkers. The complete pedagogical requirements are shown in Figure~\ref{fig:shifted_requirements} (b).

\section{Detailed Evaluation Metrics}

This section provides detailed definitions and computation procedures of all evaluation metrics.

\subsection{Metrics}

\noindent\textbf{Knowledge Allocation.}
For knowledge allocation evaluation, we consider knowledge coverage, importance-aware allocation and consistency with pedagogical importance.

\textit{Knowledge Coverage Density (KCD)} measures the balance between knowledge-point density and knowledge combination diversity:
$
\mathrm{KCD}=D_{\mathrm{kp}}\cdot D_{\mathrm{comb}},
$
where
$
D_{\mathrm{kp}}=N_{\mathrm{kp}}/N_Q
$
denotes the average number of knowledge points covered per question, and
$
D_{\mathrm{comb}}=N_{\mathrm{comb}}/N_Q
$
denotes the diversity of distinct knowledge point combinations. Here, $N_{\mathrm{kp}}$ is the total number of knowledge point occurrences, $N_{\mathrm{comb}}$ is the number of unique knowledge point combinations, and $N_Q$ is the total number of generated questions. KCD encourages question banks with both high knowledge-point density and diverse knowledge combinations, while penalizing cases with only dense coverage or only diverse combinations.

\textit{Weighted Importance Coverage (WIC)} evaluates whether generated questions cover important knowledge points:
$
\mathrm{WIC}=\sum_{k_i\in\mathcal{K}_{c}} I_i,
$
where $\mathcal{K}_{c}$ denotes the set of covered knowledge points and $I_i$ is the importance score obtained from the Pedagogical Knowledge Graph.

\textit{Pearson} measures the consistency between generated knowledge allocation and pedagogical importance. Specifically, we compute the Pearson correlation between the importance score $I_i$ and the occurrence frequency of each knowledge point in the generated question bank.

\noindent\textbf{Pedagogical Alignment.}
We evaluate pedagogical alignment using an expert-designed rubric covering three aspects: format correctness, difficulty alignment and requirement alignment. Each aspect is assigned a binary score (0 or 1), and the final alignment score is averaged across the three criteria. The rubric aims to formalize expert evaluation principles rather than replace human judgment, enabling consistent assessment of whether generated questions satisfy pedagogical objectives. Detailed rubric design and evaluation procedures are described below.

\noindent\textbf{Question Generation Quality.}
We evaluate question quality from three perspectives.

\textit{Diversity} is measured by Self-BLEU. Specifically, we first compute Self-BLEU among questions associated with the same knowledge point, and then average the scores across knowledge points to obtain the overall repetition score. The final diversity score is defined as:
$
\mathrm{Diversity}=1-\mathrm{Self\text{-}BLEU},
$
where higher values indicate more diverse question generation.

\textit{Knowledge Point Combination Relevance (KPCR)} evaluates whether selected knowledge combinations are pedagogically meaningful. It is computed as the average relevance score $\rho_{ij}$ among all selected knowledge point combinations:
$
\mathrm{KPCR}
=
\frac{1}{N_Q}
\sum_{q=1}^{N_Q}
\rho_{i_qj_q},
$
where $(i_q,j_q)$ denotes the knowledge point combination used for generating question $q$.

\textit{Correctness} is evaluated using an LLM-as-a-judge evaluator based on predefined correctness criteria. Specifically, we evaluate both the correctness of knowledge point combinations and the correctness of generated questions. We design two evaluation prompts for knowledge combination assessment and a prompt for question assessment. A generated question is considered correct only when it passes both evaluations.

\subsection{Expert Annotation}
The evaluation metrics in this paper are computed on human-annotated Pedagogical Knowledge Graphs. Specifically, we invite three human experts to annotate the knowledge graphs generated by D2QB. The annotation consists of three parts.

\noindent\textit{Knowledge Point Retention.} The experts remove knowledge points that are considered redundant or unsuitable for question generation, and also delete topics that are considered redundant. In particular, they mainly remove unimportant chapter explanations, biographical introductions, and other content irrelevant to assessment.

\noindent\textit{Importance Annotation.} Following the same procedure as the model, the experts assign importance scores ranging from 1 to 5. They first score the topics under the root node, and then score the knowledge points under each topic. Specifically, the experts perform the hierarchical annotation process described in Appendix~A, and the resulting scores are converted into importance scores using the computation method in the main text. The importance scores provided by the experts are then used for metric computation.

\noindent\textit{Relevance Annotation.} The relevance scores are also obtained following the method in Appendix~A. The experts construct the relevance groupings of topics and the relevance groupings of knowledge points, and the corresponding relevance scores are computed according to the formulation in the main text.

When the experts hold conflicting judgments, they discuss the disputed cases until a consensus is reached.

\subsection{Pedagogical Alignment Evaluation Rubric}
To evaluate pedagogical alignment, we develop discipline-specific evaluation rubrics through expert consultation. Each rubric assesses generated questions across multiple dimensions, including format correctness, difficulty alignment and requirement alignment, using binary scoring (0 = does not meet the criterion, 1 = meets the criterion). An example rubric for philosophy is shown in Figure~\ref{fig:rubric-philosophy}.

For each subject, we randomly sample questions generated by D2QB and all compared methods. Three human experts independently evaluate these questions according to the predefined rubrics and provide written rationales. When disagreements occur, majority voting is applied to obtain expert reference judgments.

Based on expert evaluation principles, representative examples and annotation rationales, we construct a rubric-guided evaluation prompt for the LLM judge. The goal is not to reproduce individual human annotations, but to align the LLM judge with the underlying evaluation criteria and preferences established by experts. Specifically, the prompt defines decision boundaries for different pedagogical situations, distinguishing questions that fail to satisfy instructional objectives from those that meet acceptable pedagogical standards.

To calibrate the evaluation prompt, we iteratively refine it using an independent validation set until the LLM judge achieves consistency with expert majority decisions on rubric-based evaluations. This calibration process verifies that the LLM judge has captured the core evaluation criteria defined by experts. The calibrated prompt is then applied to all compared methods for scalable and consistent pedagogical alignment evaluation.

\subsection{Correctness Evaluation}
Correctness is evaluated via LLM-as-judge. We use a two-stage validation: (1) knowledge-pair validity: the judge verifies that the two knowledge points in each pair form a pedagogically meaningful connection. (2) QA validity: the judge checks whether the question is reasonable, the answer is accurate and the format includes a proper answer. A question is scored correct only if both stages pass. The final accuracy is reported as the proportion of questions passing both checks.

\begin{tcolorbox}[
    colback=lightgreenbg,
    colbacktitle=greenbg,
    coltitle=black,
    colframe=greenbg,
    title=Knowledge Point Combination Evaluation Prompt]

You are a professional exam setter assessing whether a given knowledge list (one or two elements) is acceptable.

- One element : automatically return true.

- Two elements : verify the pair has sound pedagogical logic and meaningful connections — not forced or arbitrary.

\end{tcolorbox}

\begin{tcolorbox}[
    colback=lightgreenbg,
    colbacktitle=greenbg,
    coltitle=black,
    colframe=greenbg,
    title=Question Correctness Evaluation Prompt]

You are given a question along with its reference answer and analysis. Please verify the following items:

1. Whether the question itself is reasonable. Do not reject a question solely because of minor impressions in wording that are clearly resolved by the standard conventions of the related subfield.

2. Whether the reference answer is accurate.

3. Whether the format is standardized: ensure that valid answers or evaluation criteria be attached.

Return true only when all above requirements are fully satisfied. If any requirement fails to be met, return false together with a concise
reason.

\end{tcolorbox}

\section{Experiment Setup}
In this section, we present the experimental setup of D2QB and all compared methods.

\noindent\textbf{D2QB Setup.}
We use DeepSeek-V4-Pro as the backbone model with reasoning disabled. For the Requirement Analysis, Graph Generation and Knowledge Allocation modules, we set the temperature to 0.3 to ensure stable knowledge understanding and planning. For Question Generation, we set the temperature to 0.7 to encourage diverse question design.

\noindent\textbf{Minimal LLM-only Pipeline Setup.}
To evaluate the capability of general-purpose LLMs for scalable question bank construction, we construct a minimal LLM-only pipeline by removing all core modules of D2QB while retaining a basic generation pipeline.

The pipeline consists of three stages. First, it performs knowledge point extraction using the same document chunking and extraction procedure as D2QB. Second, it performs knowledge combination proposal by dividing the extracted knowledge graph into overlapping chunks. For each chunk, the LLM is prompted to generate a fixed number of knowledge point combinations with prompt emphasis on selecting important knowledge and relevant knowledge pairs while considering diversity. The same process is applied to all chunks independently. Finally, questions are directly generated from the selected knowledge combinations without question planning, memory guidance, or refinement mechanisms.

Compared with retrieval-based or knowledge-graph-guided approaches, this pipeline provides the LLM with a relatively unconstrained planning space while alleviating long-context limitations through chunk-based processing. This design enables us to evaluate the intrinsic planning capability of general-purpose LLMs under scalable settings and compare it with D2QB's structured knowledge planning framework.

For this baseline, the temperature is set to 0.3 for knowledge extraction and combination proposal, and 0.7 for final question generation. We evaluate GPT-5.2, Gemini-3.1-Flash-Lite, and DeepSeek-V4-Pro with reasoning disabled. This setting avoids unstable outputs caused by excessive reasoning behaviors during large-scale knowledge planning.

\noindent\textbf{EduAgentQG Setup.}
We adapt the multi-agent question generation framework EduAgentQG as a baseline for comparison. The original system adopts a Planner--Writer--Solver--Checker pipeline with score-based iterative refinement, primarily designed for mathematics exam question generation with fixed computational and proof-oriented formats.

To enable fair comparison with D2QB across multiple disciplines, we perform prompt-level adaptations while preserving the original agent architecture. For input understanding, we extend the Planner prompt to incorporate pedagogical requirements and replace the original math-specific knowledge-point representation with the structured knowledge representation used in our experiments, without providing importance and relevance annotations. We further modify the Writer prompt to support diverse question types specified by pedagogical requirements.
For knowledge planning and question generation, we remove the original domain-specific constraints and allow the Planner to select knowledge points from the retrieved candidates. The Writer is also instructed to generate questions based on the selected knowledge points, including the possibility of composing questions involving multiple knowledge points when appropriate. These adaptations make EduAgentQG applicable to general-domain question generation while preserving its original agent-based paradigm.

The adapted system uses a temperature of 0.3 for planning and evaluation, and 0.7 for question generation. We set the number of planning rounds to 1 and the number of rewriting rounds to 2.

\noindent\textbf{Savaal Setup.}
We adapt Savaal, a retrieval-augmented question generation framework, as another baseline for comparison. The original system extracts key ideas from raw documents through a MapReduce-based process, ranks them using LLM-based importance estimation, retrieves relevant passages and generates questions through an LLM prompting strategy.

To enable fair comparison with D2QB across multiple disciplines, we perform input and prompt-level adaptations while preserving the original retrieval-augmented generation paradigm. For input understanding, we bypass the original main idea extraction stage and provide the structured knowledge representation used in our experiments. Each knowledge node is associated with its importance score, while the importance and relevance annotations introduced by D2QB are not provided. This allows Savaal to operate on a consistent knowledge structure without incorporating D2QB's knowledge planning signals.

For knowledge selection and planning, Savaal follows an importance-ranked traversal strategy. Specifically, knowledge points are first ranked according to their importance scores and then sequentially selected from the ranked list until the predefined generation budget is reached. For example, given ranked knowledge points $a>b>c$, Savaal first selects $a$, followed by $b$ and $c$, and repeats this traversal when additional knowledge points are required. The selected knowledge points are then provided to the LLM for question generation. This adaptation enables Savaal to support multi-knowledge question generation while maintaining its retrieval-based selection paradigm.

For question generation, we extend the original prompt to incorporate pedagogical requirements and support diverse question formats across different disciplines. The model temperature is set to 0.7 for question generation.

\section{Experimental Results}
In this section, we present the detailed experimental results corresponding to Q2, Q3, Q4 and Q5.

\noindent\textbf{Detailed Adaptability Analysis (Q2).}
To further analyze D2QB's adaptability under shifted pedagogical requirements, we provide detailed experimental results in Table~\ref{tab:Q2}. 

For computer science, Setting~1 targets computer science graduate students and requires scenario-based practical questions focusing on programming skills and system-level understanding, while Setting~2 targets humanities students and emphasizes practical scenarios that do not require specialized coding knowledge, as shown in Figure~\ref{fig:shifted_requirements}. Thus, the learner profile and assessment objectives are substantially different between the two settings.

For philosophy, Setting~1 targets philosophy undergraduates with scenario-based short-answer questions emphasizing philosophical concepts and reasoning, whereas Setting~2 targets history students with the same question format but focuses on historical interpretation and analysis. Although the assessment format remains unchanged, the underlying knowledge focus and evaluation criteria differ.

The results in Table~\ref{tab:Q2} show that D2QB maintains strong pedagogical alignment under shifted learner profiles and assessment objectives while generating distinct Pedagogical Knowledge Graphs and question banks. Furthermore, the overall performance remains stable in knowledge allocation and question quality preservation. For computer science, questions generated for humanities students (Setting~2) still achieve relatively high alignment under the computer science rubric (Setting~1), while computer science-oriented questions show lower alignment under the humanities rubric, indicating that specialized computer science requirements introduce additional difficulty for non-computer science learners. For philosophy, both cross-setting alignment scores are lower, reflecting the distinct knowledge focuses between philosophy and history despite the shared short-answer format.

These results demonstrate that D2QB can adapt both knowledge planning and question generation according to varying learner profiles and assessment objectives.

\noindent\textbf{Experiment Results for Scalability (Q3).}
We evaluate the scalability of D2QB from two perspectives: question bank expansion and knowledge combination complexity. 

First, we investigate the impact of scaling the question bank size on knowledge planning and question generation performance. We compare D2QB with an LLM-only baseline. 
Unlike D2QB, which performs explicit knowledge allocation through the proposed Pedagogical Knowledge Graph and IRD-based selection mechanism, the LLM-only baseline receives knowledge graph chunks and freely combines knowledge points within each chunk. We also provide prompts that encourage the LLM to prioritize important knowledge points while considering question diversity, enabling open-ended exploration of knowledge combinations without explicit allocation constraints. RAG-based methods such as EduAgentQG and Savaal are not considered in this experiment because their retrieval-centered pipelines mainly operate within a localized knowledge scope, which limits their ability to perform global knowledge combination planning as the question bank scales.

As shown in Table~\ref{tab:Q3-1}, D2QB maintains stable performance in knowledge planning, pedagogical alignment and question quality preservation as the number of generated questions increases. In particular, WIC consistently improves with larger question banks, while KCD remains relatively stable, indicating that D2QB effectively expands question banks without sacrificing knowledge coverage efficiency. In contrast, although the LLM-only baseline achieves competitive KPCR by prioritizing highly important knowledge points, its lower KCD and WIC suggest a tendency toward concentrated knowledge selection rather than balanced coverage expansion.

Second, we evaluate scalability under increasing knowledge combination complexity, as shown in Table~\ref{tab:Q3-2}. We focus on the computer science and philosophy datasets, where integrating multiple related concepts naturally reflects complex reasoning processes and assessment objectives. In contrast, disciplines such as mathematics and medicine typically exhibit more independent knowledge structures, where individual concepts are more likely to be assessed separately. Therefore, these datasets provide more representative scenarios for evaluating knowledge integration scalability.

To construct a challenging comparison setting, competing methods are allowed to incorporate up to $n$ knowledge points for question generation. Specifically, RAG-based methods select up to $n$ knowledge points from retrieved candidates, while LLM-only methods are instructed through prompts to freely plan knowledge combinations during generation.

As the number of knowledge points involved in each question increases from 2 to 4, D2QB consistently improves KCD while preserving pedagogical alignment and question quality. In contrast, the LLM-based baseline tends to repeatedly focus on a limited subset of knowledge points, leading to less efficient knowledge coverage expansion. RAG-based methods such as EduAgentQG and Savaal exhibit only marginal improvements in KCD, suggesting that retrieval-based selection alone may be insufficient for constructing diverse and pedagogically coherent multi-point combinations. This indicates that local knowledge combination decisions by LLMs tend to favor simpler associations rather than globally optimized multi-knowledge integration.

This advantage is attributed to the IRD mechanism, which jointly considers knowledge importance, relevance and diversity to provide a focused candidate set for LLM-based selection. By reducing the search space while preserving essential pedagogical signals, D2QB enables more effective integration of multiple knowledge points.

Overall, these results demonstrate that D2QB can effectively scale to larger question banks and more complex knowledge integration scenarios while maintaining balanced knowledge coverage, pedagogical alignment and question quality.

\noindent\textbf{Experiment Results for Module Contribution (Q4).}
We provide detailed ablation results corresponding to Q4 in Tables~\ref{tab:q4-1} and~\ref{tab:q4-2}.

As shown in Table~\ref{tab:q4-1}, removing the Requirement Analysis module leads to consistent decreases in knowledge planning performance across computer science, medicine and philosophy, particularly in graph similarity metrics. This indicates that requirement analysis provides essential guidance for constructing personalized knowledge plans. The alignment score also decreases notably, especially for philosophy, where questions require more open-ended scenario understanding. In contrast, mathematics, medicine and computer science exhibit smaller degradation, potentially because their assessment formats are relatively more structured. These results highlight the importance of requirement analysis for flexible and open-ended educational scenarios.

Removing the Knowledge Allocation module significantly reduces Pearson correlation between knowledge importance and allocation frequency, demonstrating the effectiveness of the IRD-based selection mechanism in importance-aware knowledge planning.

Table~\ref{tab:q4-2} further verifies the effectiveness of the memory-guided question design strategy and refinement mechanism. Since all variants use the same proposed knowledge combinations, their knowledge planning metrics and KPCR remain unchanged. The results show that the memory module improves alignment, particularly for open-ended philosophy questions, indicating that historical design patterns provide useful guidance for complex question generation. Meanwhile, diversity and correctness exhibit different trade-offs across datasets, while D2QB consistently maintains a favorable balance between diverse generation and question correctness.

\begin{figure}[th]
\centering
\begin{subfigure}{\columnwidth}
\centering
\includegraphics[width=\linewidth]{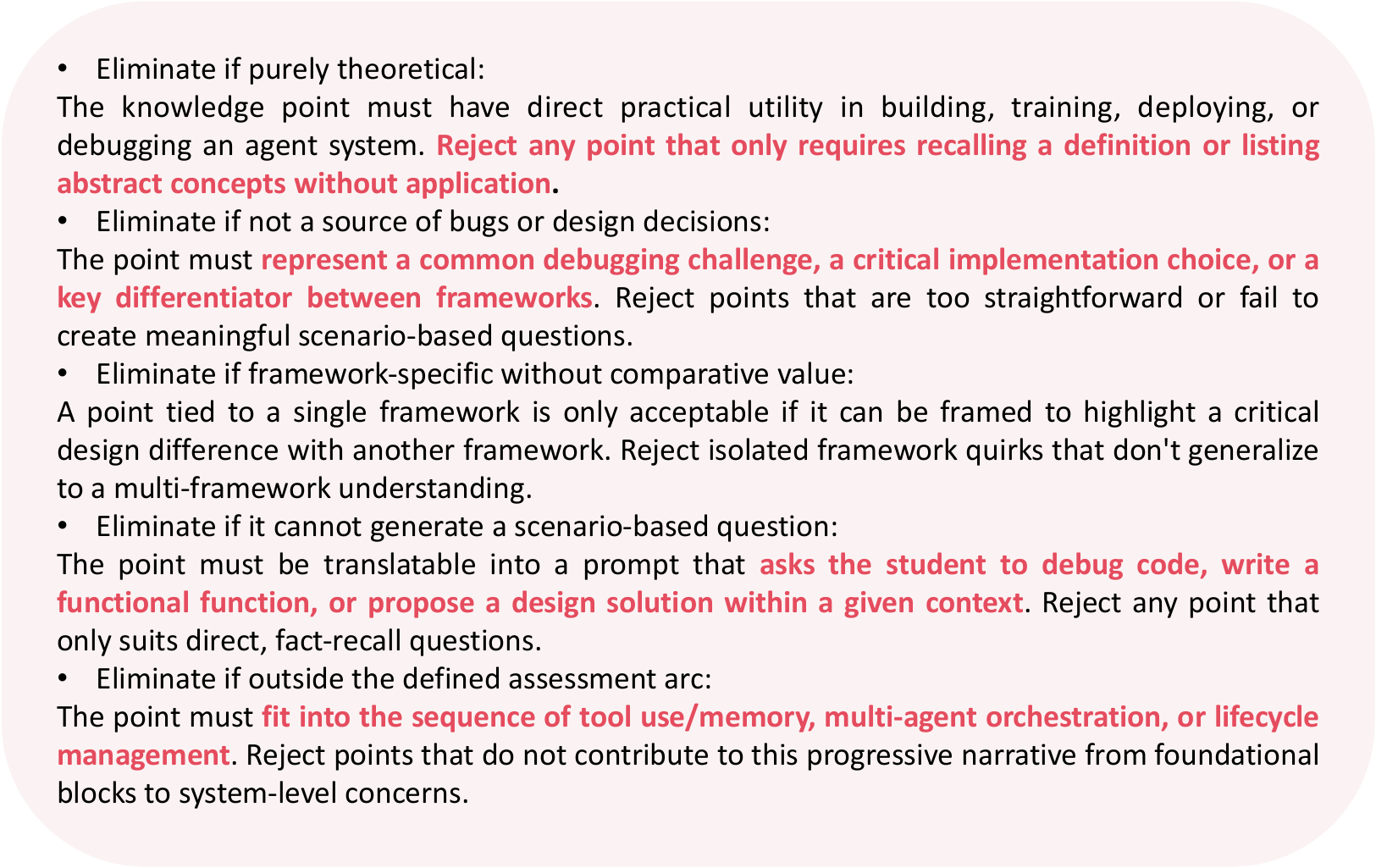}
\caption{Knowledge selection principle of Setting~1}
\label{fig:selprinciple_a}
\end{subfigure}

\begin{subfigure}{\columnwidth}
\centering
\includegraphics[width=\linewidth]{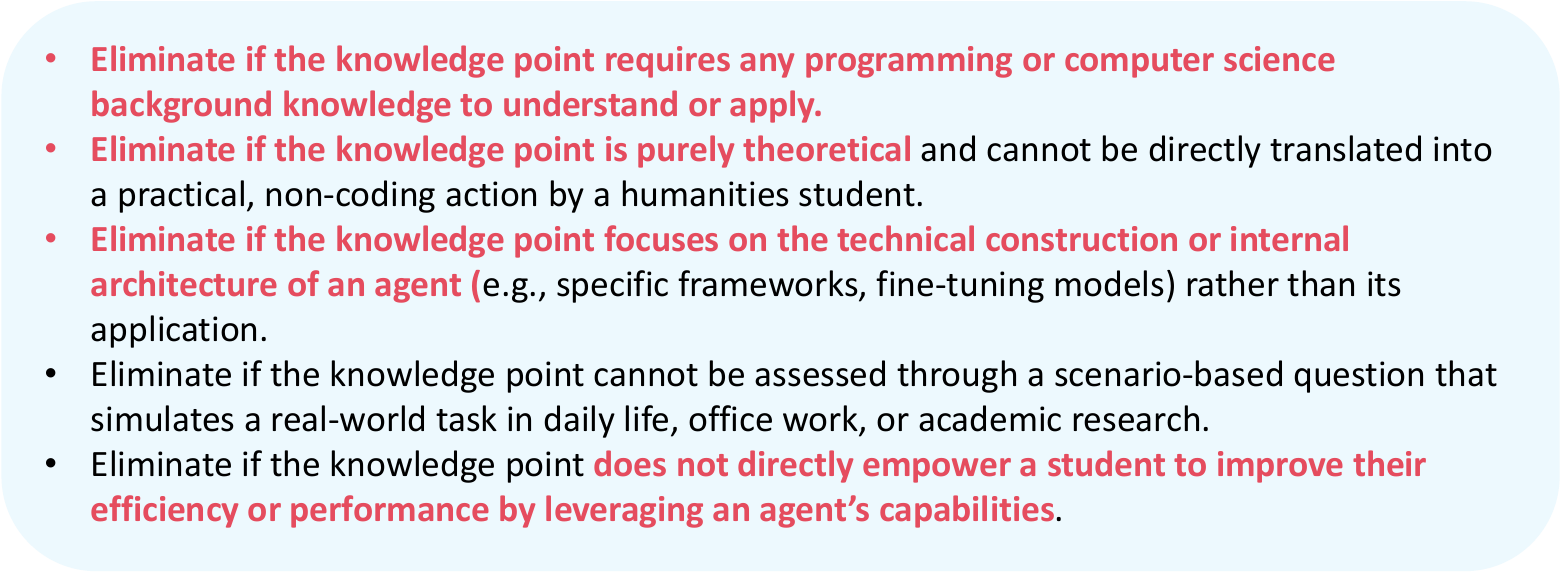}
\caption{Knowledge selection principle of Setting~2}
\label{fig:selprinciple_b}
\end{subfigure}

\caption{Knowledge selection principles of Setting 1 and Setting 2.}
\label{fig:selection_principle}
\end{figure}

\noindent\textbf{Case Study of Personalized Knowledge Planning (Q5).}
We analyze the generated knowledge selection principles $P_{\mathrm{Sel}}$ under Setting~1 and Setting~2 to illustrate how D2QB adapts knowledge planning to different learner profiles. The complete generated principles are provided in Figure~\ref{fig:selection_principle}.

For computer science, Setting~1 targets graduate students and generates selection principles emphasizing advanced technical understanding, such as large language model mechanisms, implementation challenges and coding-related knowledge. In contrast, Setting~2 targets humanities students and introduces different selection criteria that prioritize accessible and practical knowledge, while excluding concepts that are purely theoretical or require specialized programming skills.

These distinct selection strategies lead to different knowledge allocations even from the same educational document. For example, the same knowledge points can be selected and combined differently under the two settings, resulting in question scenarios with different technical depth and application requirements. 

This case study demonstrates that D2QB transforms learner profiles and pedagogical requirements into personalized knowledge selection strategies, enabling adaptive knowledge planning and difficulty control for diverse educational scenarios.

We showcase the final output in Figure~\ref{fig:cs_example_question} and~\ref{fig:cs-set_example_question}, along with generated question examples across three disciplines: mathematics in Figure~\ref{fig:math_example_question}, medicine in Figure~\ref{fig:medicine_example_question}, and philosophy in Figure~\ref{fig:philosophy_example_question} and~\ref{fig:philosophy-set_example_question}.

\begin{table}[t]
\centering
\small
\label{tab:sampling_compare}
\begin{tabular}{l| l | c | c |c}
\toprule
Datasets & Methods &  Comb. Acc  & KPCR & KCD \\
\midrule
\multirow{3}{*}{Math}
& LLM          & \textbf{0.9141} & \underline{0.9013} & 1.9246 \\
& Random       & 0.8210          & 0.8981          & \underline{1.9852} \\
& Temperature  & \underline{0.8233}          & \textbf{0.9028} & \textbf{1.9854} \\
\midrule
\multirow{3}{*}{Medicine}
& LLM          & \textbf{0.8067} & \textbf{0.7337} & \underline{1.9590} \\
& Random       & 0.6938          & \underline{0.7224}          & \textbf{2.0000} \\
& Temperature  & \underline{0.7089}          & 0.7151          & \textbf{2.0000} \\
\midrule
\multirow{3}{*}{CS}
& LLM          & \textbf{0.8674} & \textbf{0.8285} & 1.8385 \\
& Random       & \underline{0.7615}          & 0.7816          & \textbf{1.8916} \\
& Temperature  & 0.7378          & \underline{0.7853}          & \underline{1.8757} \\
\midrule
\multirow{3}{*}{Philosophy}
& LLM          & \textbf{0.8255} & \textbf{0.8808} & 1.8950 \\
& Random       & 0.7972          & \underline{0.8270}          & \underline{1.9865} \\
& Temperature  & \underline{0.8095}          & 0.8175          & \textbf{1.9932} \\
\bottomrule
\end{tabular}
\caption{Comparison of different knowledge sampling strategies. The LLM-based selector achieves the best knowledge combination accuracy while maintaining strong relevance and coverage density, demonstrating its effectiveness in selecting high-quality knowledge combinations.}
\label{tab:IRD_selector}
\end{table}

\section{Additional Analysis}
In this section, we present additional analyses of the IRD selection mechanism and the knowledge diversity--accuracy trade-off.

\noindent\textbf{Analysis of IRD Selection Mechanism.}
In the IRD mechanism, we adopt an LLM-based selector for knowledge combination selection. To further validate its effectiveness, we compare it with two alternative strategies: top-$p$-temperature-based prediction and top-$p$ random selection. For the top-$p$-temperature-based prediction method, knowledge points are first ranked according to their predicted scores, and candidates are sampled from the top-$p$ set with different temperature values. The rationality of the resulting knowledge combinations is then evaluated by an LLM judge. 
As shown in Table~\ref{tab:IRD_selector}, the LLM-based selector achieves the highest accuracy in knowledge combination selection, demonstrating its stronger capability in identifying semantically and pedagogically appropriate knowledge combinations.

Compared with retrieval-based strategies relying on semantic similarity or score-based selection methods based on top-$p$ prediction and random sampling, the LLM-based selector can better capture the underlying relationships among knowledge points rather than relying solely on numerical ranking signals.
Meanwhile, the proposed IRD mechanism combines explicit computational modeling with LLM-based decision making. The importance, relevance and diversity of knowledge combinations are first quantified to provide structured guidance, while the final selection is performed by the LLM to incorporate higher-level pedagogical reasoning. This hybrid design effectively combines the advantages of controllable optimization and flexible reasoning, leading to more reliable knowledge planning.

\noindent\textbf{Analysis of Knowledge Diversity-Accuracy Trade-off.}
To further understand the influence of knowledge combination diversity on question generation quality, we analyze how expanding knowledge combinations affects the final generation outcomes. Specifically, we investigate whether introducing richer knowledge interactions through the Importance-Relevance-Diversity (IRD) mechanism compromises the quality of generated questions.

\begin{figure*}[thbp]
    \centering
    \includegraphics[width=\linewidth]{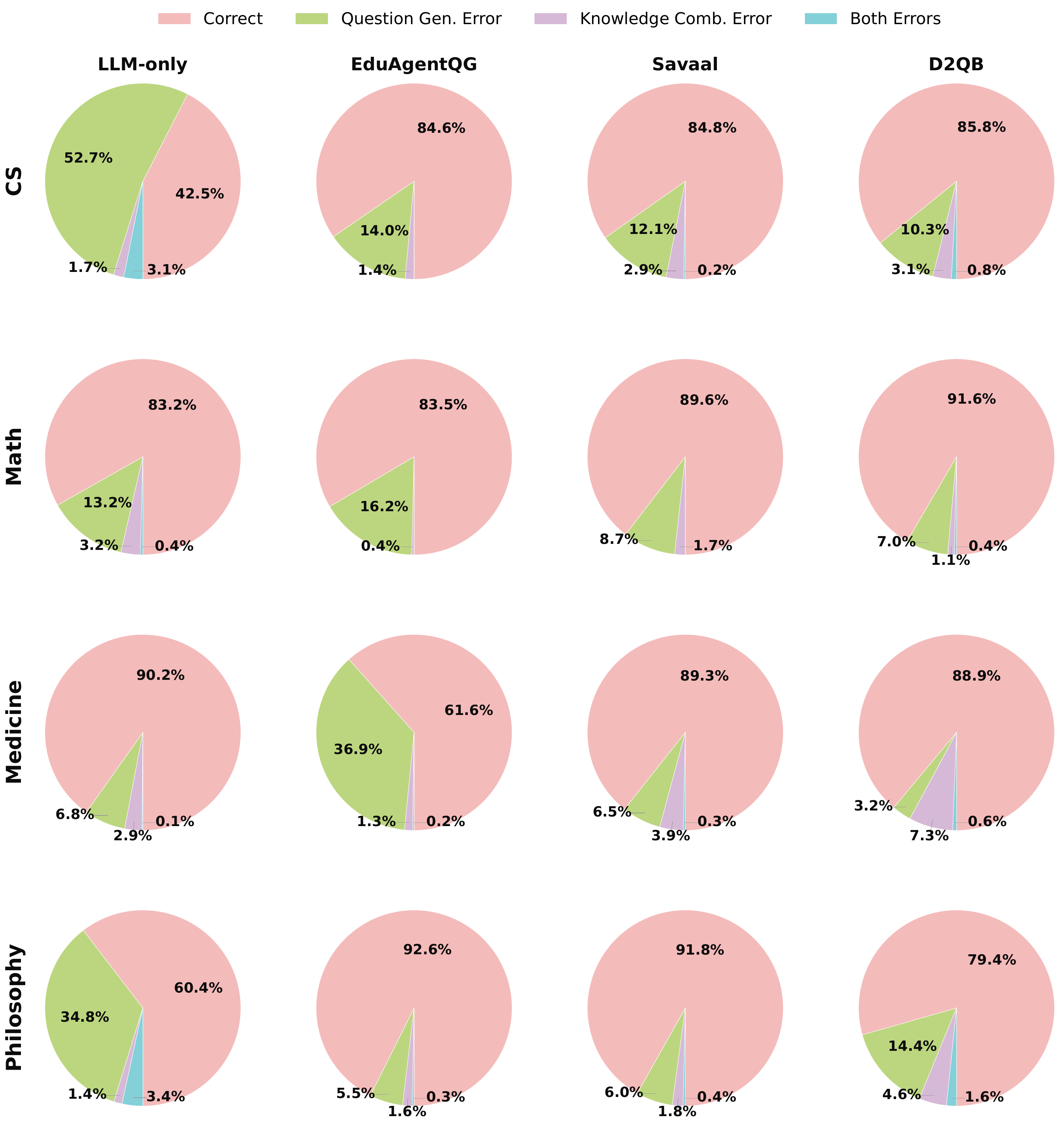}
    \caption{Error distribution analysis across different disciplines. Each pie chart presents the proportion of correct questions, knowledge combination errors, and question generation errors for different methods, showing that D2QB maintains stable question accuracy while exploring richer knowledge combinations.}
    \label{fig:all_pie}
\end{figure*}

\begin{figure*}[htbp]
    \centering
    \includegraphics[width=\linewidth, keepaspectratio]{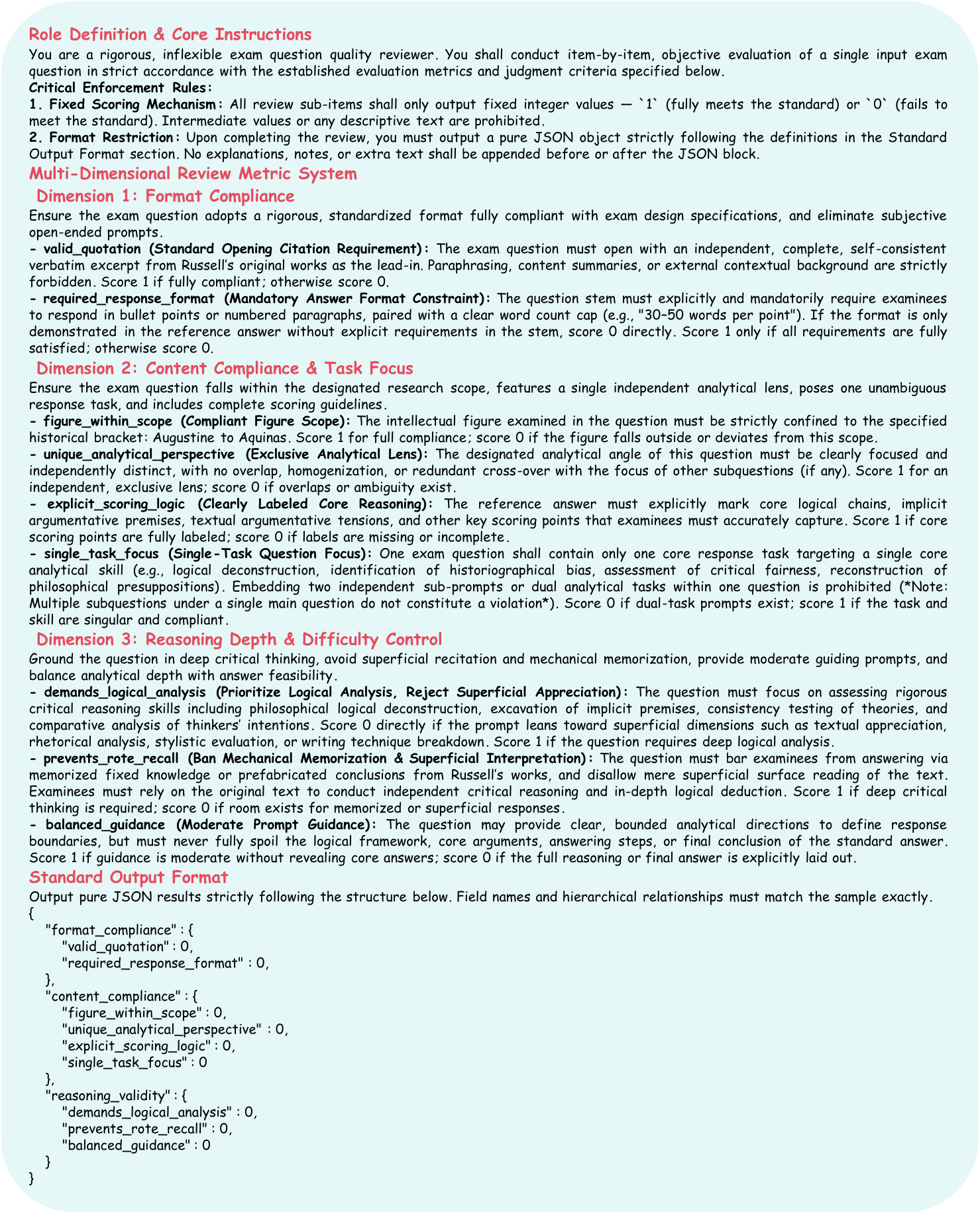}
    \caption{Pedagogical alignment rubric for philosophy.}
    \label{fig:rubric-philosophy}
\end{figure*}

\begin{figure*}[htbp]
    \centering
    \includegraphics[width=0.9\linewidth]{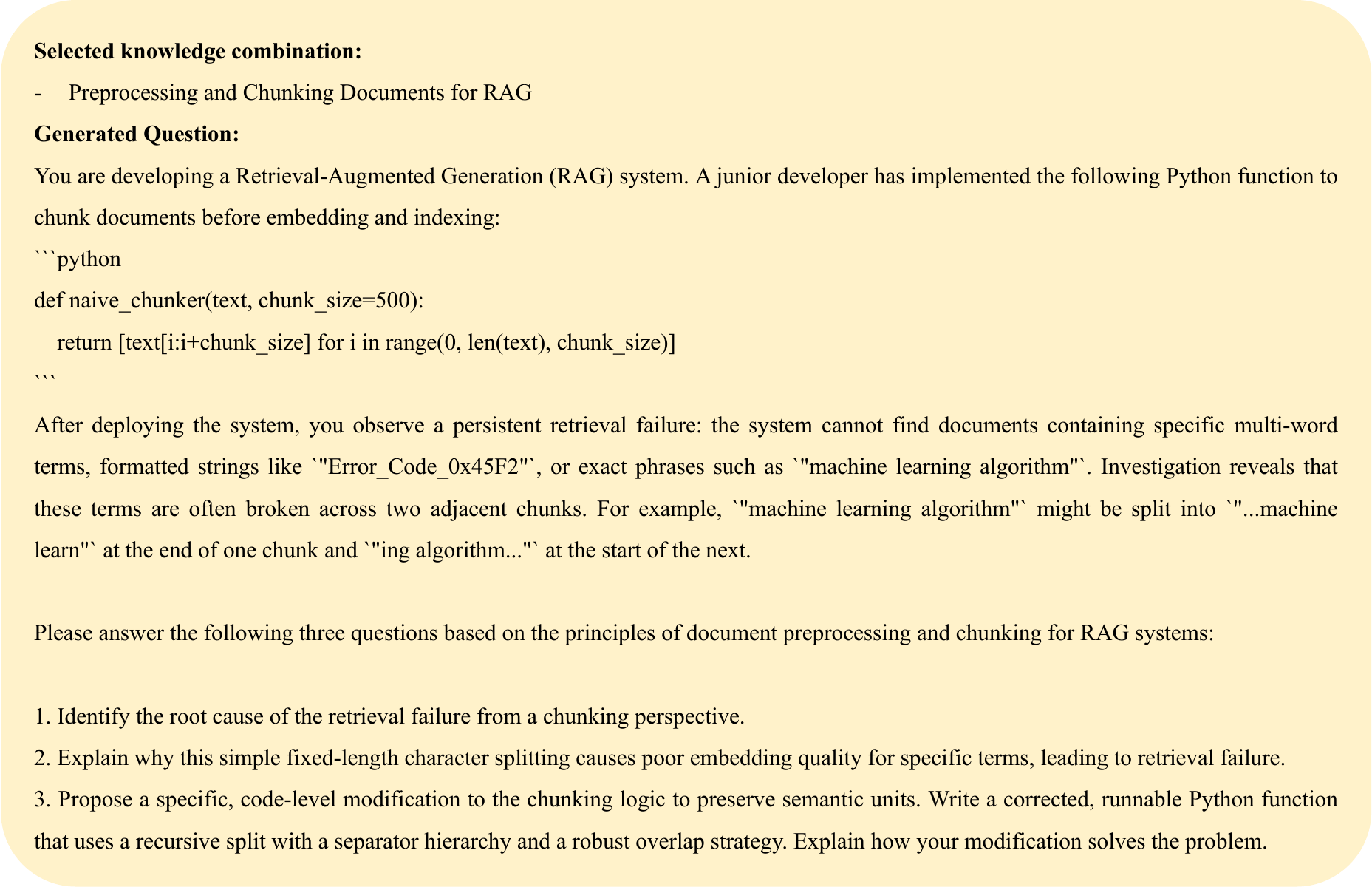}
    \caption{Question generated by D2QB in computer science based on \textit{Hands-on AA}.}
    \label{fig:cs_example_question}
\end{figure*}

\begin{figure*}[htbp]
    \centering
    \includegraphics[width=0.9\linewidth]{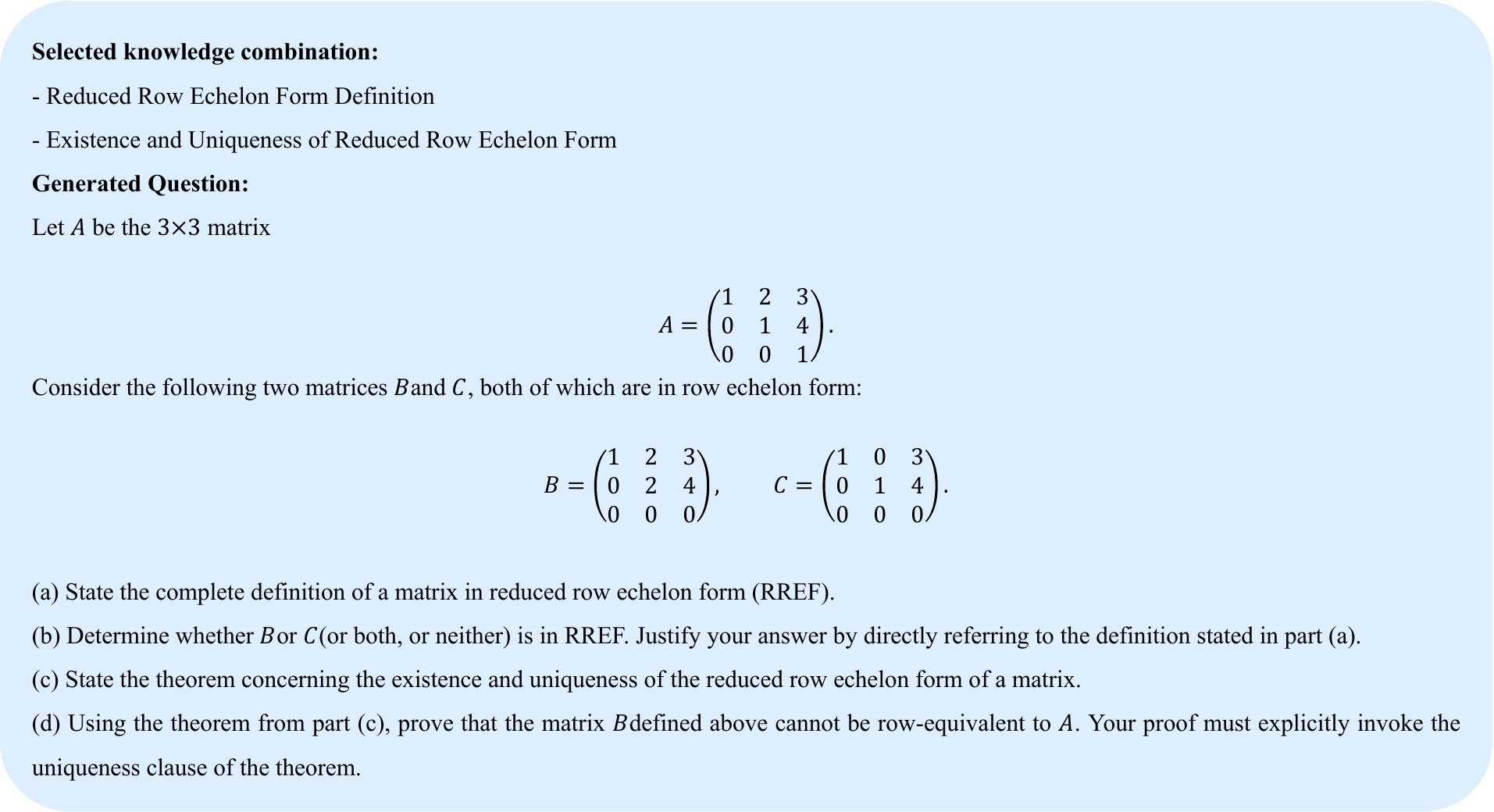}
    \caption{Question generated by D2QB in mathematics based on \textit{Interactive Linear Algebra}.}
    \label{fig:math_example_question}
\end{figure*}

\begin{figure*}[htbp]
    \centering
    \includegraphics[width=0.9\linewidth]{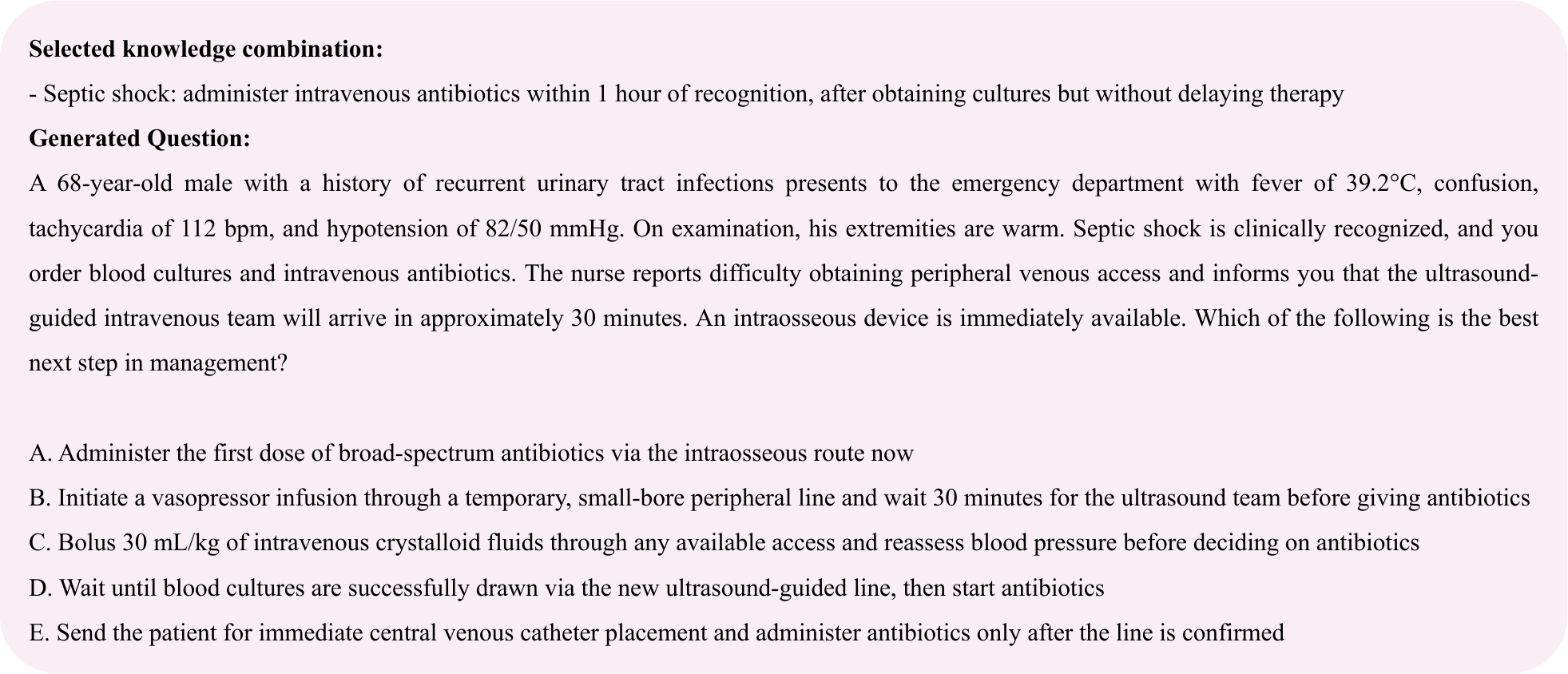}
    \caption{Question generated by D2QB in medicine based on \textit{Emergency Internal Medicine}.}
    \label{fig:medicine_example_question}
\end{figure*}

\begin{figure*}[htbp]
    \centering
    \includegraphics[width=0.9\linewidth]{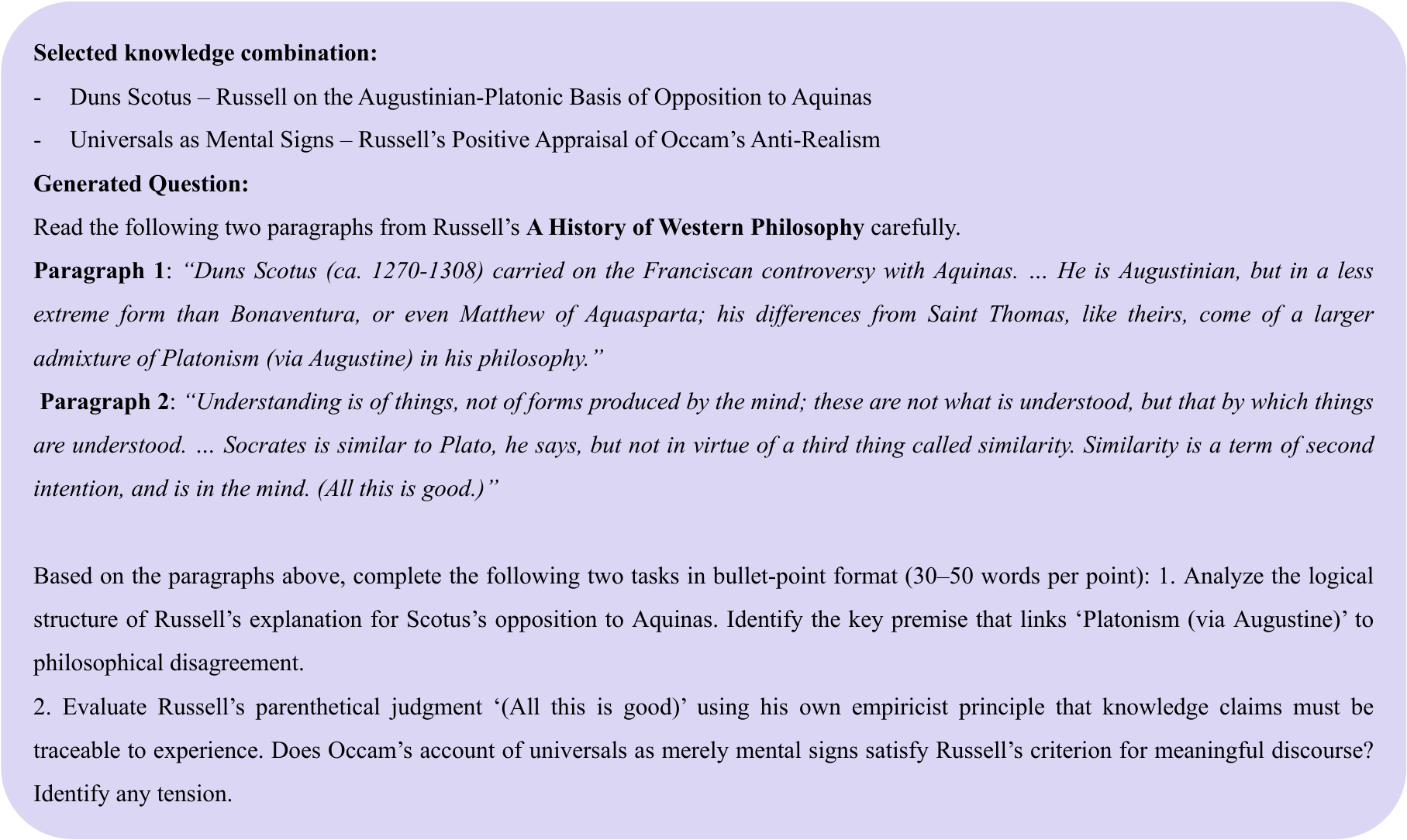}
    \caption{Question generated by D2QB in philosophy based on \textit{History of Western Philosophy}.}
    \label{fig:philosophy_example_question}
\end{figure*}

\begin{figure*}[htbp]
    \centering
    \includegraphics[width=0.9\linewidth]{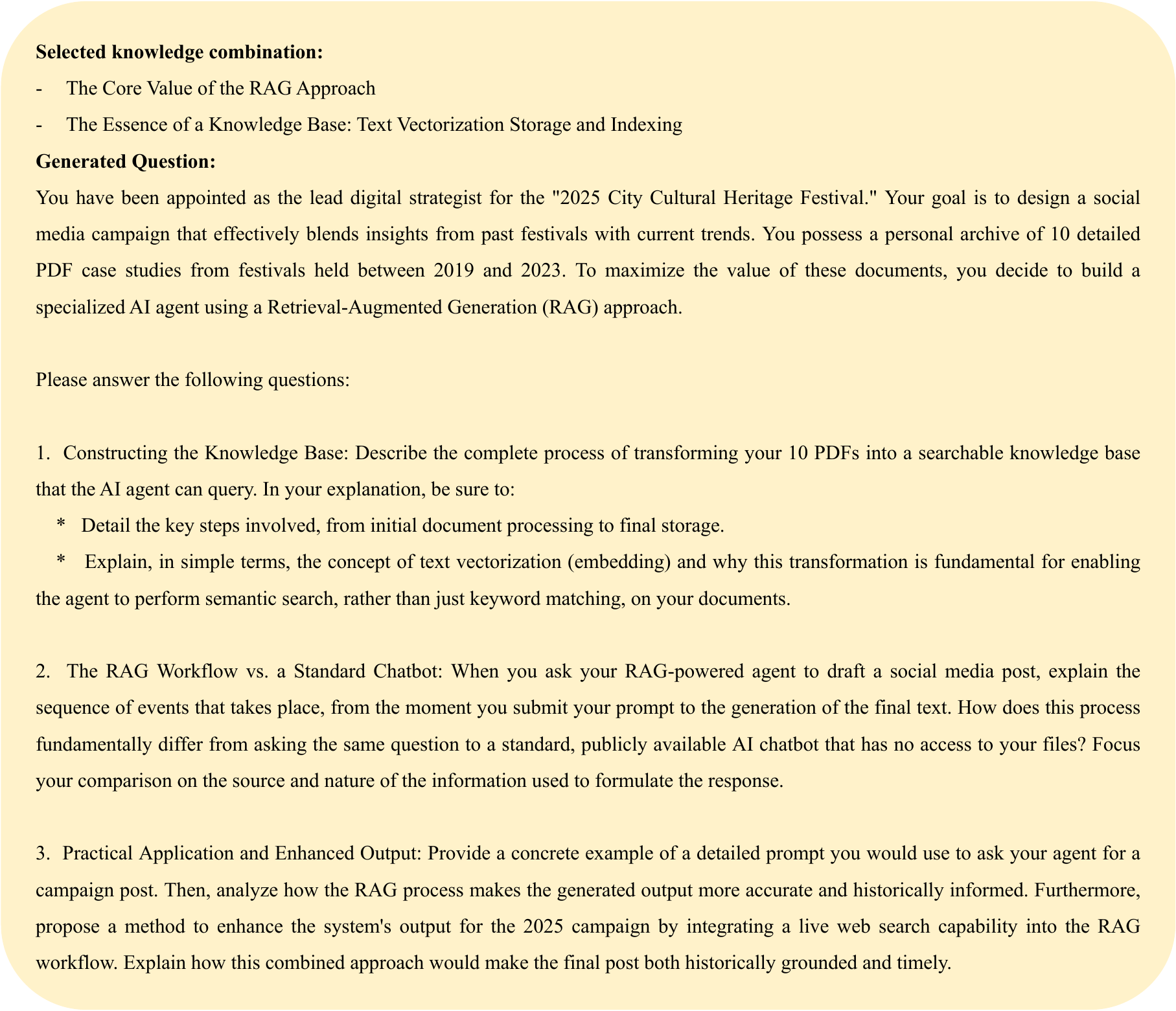}
    \caption{Question generated by D2QB in computer science based on \textit{Hands-on AA} with shifted pedagogical requirement.}
    \label{fig:cs-set_example_question}
\end{figure*}

\begin{figure*}[htbp]
    \centering
    \includegraphics[width=0.9\linewidth]{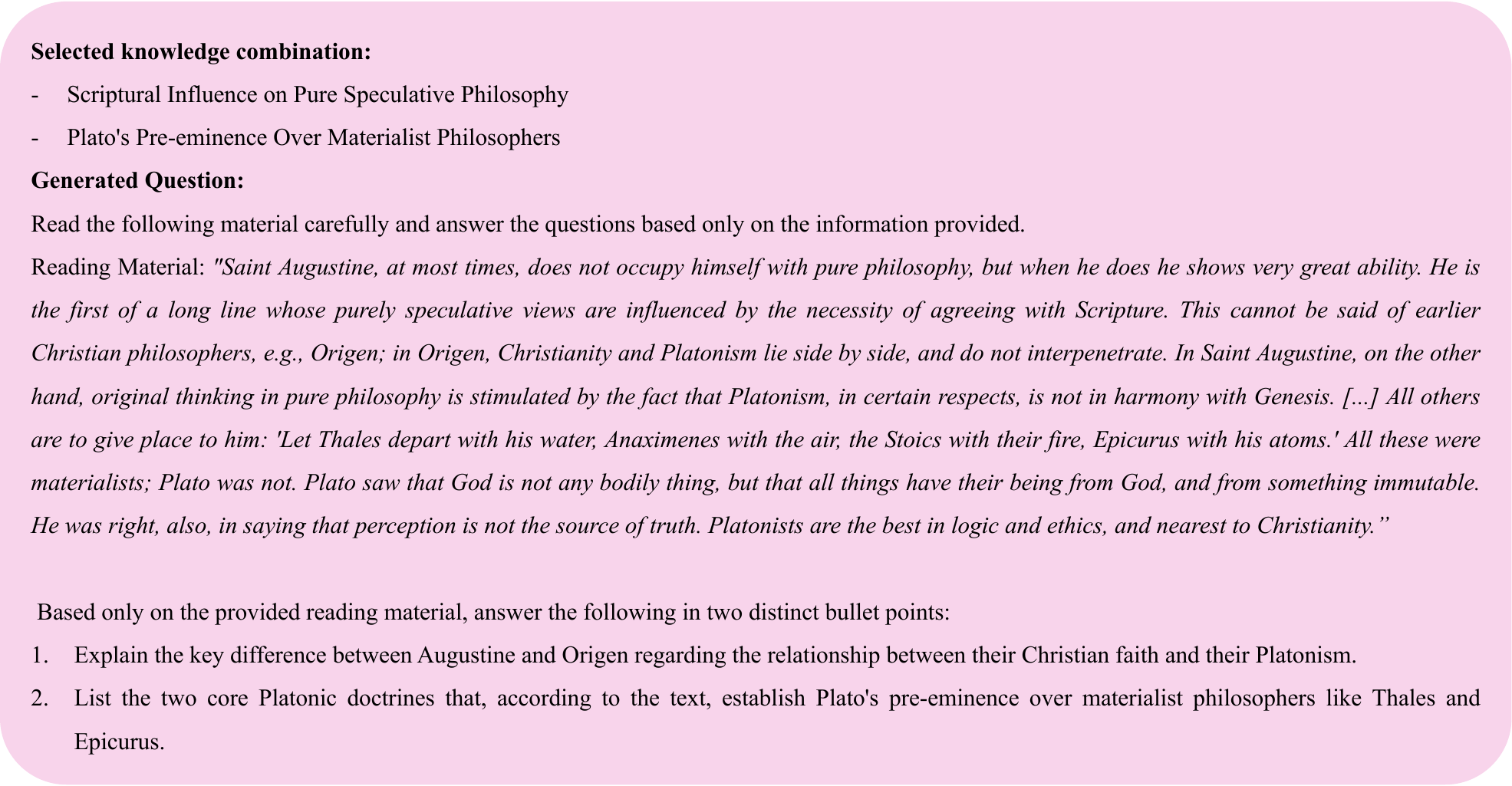}
    \caption{Question generated by D2QB in philosophy based on \textit{History of Western Philosophy} with shifted pedagogical requirement.}
    \label{fig:philosophy-set_example_question}
\end{figure*}

As shown in Figure~\ref{fig:all_pie}, D2QB achieves comparable question accuracy with baseline methods on mathematics, computer science and medicine, while showing a slight decrease on philosophy. This difference mainly stems from the inherent characteristics of philosophy-oriented questions, where scenario construction requires more abstract reasoning and stronger semantic alignment among knowledge points. Therefore, generating high-quality questions in philosophy remains challenging even with effective knowledge planning.

To further analyze, we decompose generation errors into two categories: knowledge combination errors and question generation errors. The results show that D2QB introduces more challenging knowledge combinations, leading to a higher pair-level error rate. However, this increase does not compromise the final question quality. Instead, D2QB reduces question generation errors, resulting in stable overall question accuracy across different domains.

By explicitly modeling knowledge importance, relevance and diversity, IRD encourages richer knowledge interactions while maintaining the quality of generated questions. Meanwhile, the refinement mechanism further enhances the correctness and coherence of generated questions without sacrificing knowledge coverage.

Furthermore, consistent with the results in Q1, D2QB demonstrates stronger advantages in knowledge-level evaluation. In philosophy, where knowledge alignment is inherently challenging, baseline methods such as Savaal and EduAgentQG achieve lower alignment and KPCR scores, whereas D2QB consistently outperforms them across alignment, KPCR, WIC and Pearson correlation metrics. These results reveal a trade-off between knowledge combination diversity and generation difficulty: exploring richer knowledge interactions may introduce more challenging combinations, but enables broader and more balanced knowledge coverage.

Overall, these findings verify that IRD effectively expands the knowledge combination space while maintaining reliable question generation performance, achieving a better balance between knowledge richness and question correctness.

\begin{table*}[ht]
\centering
\small
\begin{tabularx}{\linewidth}{l|Y|YY|YY|cYc|YYY}
\toprule
\multirow{2}{*}{\textbf{Datasets}} 
& \multirow{2}{*}{\textbf{Settings}}
& \multicolumn{2}{c|}{\textbf{Graph Jaccard}$\uparrow$} 
& \multicolumn{2}{c|}{\textbf{Alignment}$\uparrow$} 
& \multicolumn{3}{c|}{\textbf{Knowledge Planning}} 
& \multicolumn{3}{c}{\textbf{Quality Preservation}} \\
\cmidrule(lr){3-4} \cmidrule(lr){5-6} \cmidrule(lr){7-9} \cmidrule(lr){10-12}
& & \textbf{Setting~1} & \textbf{Setting~2} & \textbf{Setting~1} & \textbf{Setting~2} & \textbf{KCD}$\uparrow$ & \textbf{WIC}$\uparrow$ & \textbf{Pearson}$\uparrow$ & \textbf{Diversity}$\uparrow$ & \textbf{KPCR}$\uparrow$ & \textbf{Acc}$\uparrow$ \\
\midrule
\multirow{2}{*}{CS}
& Setting~1 & -- & 0.1429 & 0.8723 & 0.7005 & 1.5481 & 0.8206 & 0.8973 & 0.9829 & 0.8785 & 0.8583 \\
& Setting~2 & 0.1429 & -- & 0.8158 & 0.9027 & 1.5197 & 0.8952 & 0.9377 & 0.9864 & 0.8586 & 0.8678 \\
\midrule
\multirow{2}{*}{Philosophy}
& Setting~1 & -- & 0.2453 & 0.8209 & 0.6906 & 1.5974 & 0.8806 & 0.8682 & 0.9344 & 0.8038 & 0.7941 \\
& Setting~2 & 0.2453 & -- & 0.5415 & 0.8044 & 1.6978 & 1.0000 & 0.5437 & 0.9677 & 0.8784 & 0.8339 \\
\bottomrule
\end{tabularx}

\caption{D2QB adaptability across shifted pedagogical requirements. Diverse requirements generate customized Pedagogical Knowledge Graphs and aligned question banks, with stable knowledge planning and preserved output quality.}
\label{tab:Q2}
\end{table*}

\begin{table*}[ht]
\centering
\small

\begin{tabularx}{\linewidth}{Y|Y|l|cYc|Y|cYc}
\toprule
\multirow{2}{*}{\textbf{Datasets}}
& \multirow{2}{*}{\textbf{Sizes}}
&\multirow{2}{*}{\textbf{Methods}}
& \multicolumn{3}{c|}{\textbf{Knowledge Planning}}
& \multirow{2}{*}{\textbf{Alignment$\uparrow$}}
& \multicolumn{3}{c}{\textbf{Quality Preservation}} \\
\cmidrule(lr){4-6} \cmidrule(lr){8-10}
& & & \textbf{KCD}$\uparrow$ & \textbf{WIC}$\uparrow$ & \textbf{Pearson}$\uparrow$ & & \textbf{Diversity}$\uparrow$ & \textbf{KPCR}$\uparrow$ & \textbf{Acc}$\uparrow$ \\
\midrule
\multirow{6}{*}{CS}
& \multirow{2}{*}{500}
& LLM-only & 0.9288 & 0.1256 & 0.0002 & 0.7604 & 0.9462 & \textbf{0.8920} & 0.4245 \\
& & D2QB     & \textbf{1.5481} & \textbf{0.8206} & \textbf{0.8973} & \textbf{0.8723} & \textbf{0.9829} & 0.8785 & \textbf{0.8583} \\
\cmidrule{2-10}
& \multirow{2}{*}{1000}
& LLM-only & 0.7260 & 0.2320 &-0.0024 & 0.7598 & 0.9054 & \textbf{0.8632} & \textbf{0.9172} \\
& & D2QB     & \textbf{1.4842} & \textbf{0.8263} & \textbf{0.9207} & \textbf{0.8829 }& \textbf{0.9257} & 0.8414 & 0.8679 \\
\cmidrule{2-10}
& \multirow{2}{*}{2000}
& LLM-only & 0.5703 & 0.2565 & 0.0033 & 0.7559 & 0.8562 & \textbf{0.9038} & \textbf{0.9006} \\
& & D2QB     & \textbf{1.2040} & \textbf{0.8263} & \textbf{0.9374} & \textbf{0.8756} & \textbf{0.8710} & 0.8399 & 0.8780 \\
\midrule
\multirow{6}{*}{Math}
& \multirow{2}{*}{500}
& LLM-only & 0.8720 & 0.0796 & 0.0684 & 0.9822 & 0.7593 & 0.7889 & 0.8320 \\
& & D2QB     & \textbf{1.8710} & \textbf{0.9550} & \textbf{0.4622} & \textbf{0.9898} & \textbf{0.8968} & \textbf{0.8377} & \textbf{0.9156} \\
\cmidrule{2-10}
& \multirow{2}{*}{1000}
& LLM-only & 0.8563 & 0.2707 & 0.1233 & \textbf{0.9825} & 0.7690 & \textbf{0.9461} & \textbf{0.8807} \\
& & D2QB     & \textbf{1.8754} & \textbf{0.9695} & \textbf{0.6861} & 0.9772 & \textbf{0.7833} & 0.8551 & 0.8641 \\
\cmidrule{2-10}
& \multirow{2}{*}{2000}
& LLM-only & 0.7559 & 0.4333 & 0.0953 & 0.9756 & \textbf{0.7059} & \textbf{0.9615} & \textbf{0.8554} \\
& & D2QB     & \textbf{1.8091} & \textbf{0.9695} & \textbf{0.7992} & \textbf{0.9778} & 0.6756 & 0.8605 & 0.8270 \\
\midrule
\multirow{6}{*}{Medicine}
& \multirow{2}{*}{500}
& LLM-only & 1.0509 & 0.2010 & -0.0358 & 0.9376 & 0.8461 & 0.8195 & \textbf{0.9019} \\
& & D2QB     & \textbf{1.4759} & \textbf{1.0000} & \textbf{0.4749} & \textbf{0.9535} & \textbf{0.9629} & \textbf{0.8937} & 0.8892 \\
\cmidrule{2-10}
& \multirow{2}{*}{1000}
& LLM-only & 0.8329 & 0.3568 & -0.0783 & 0.9307 & 0.7392 & 0.8214 & 0.9012 \\
& & D2QB     & \textbf{1.2280} & \textbf{1.0000} & \textbf{0.4710} & \textbf{0.9509} & \textbf{0.7965} & \textbf{0.8763} & \textbf{0.9340} \\
\cmidrule{2-10}
& \multirow{2}{*}{2000}
& LLM-only & 0.6046 & 0.4499 & -0.0401 & 0.9337 & 0.6234 & 0.8167 & 0.9039 \\
& & D2QB     & \textbf{0.7387} & \textbf{1.0000} & \textbf{0.2784} & \textbf{0.9554} & \textbf{0.6804} & \textbf{0.9014} & \textbf{0.9330} \\
\midrule
\multirow{6}{*}{Philosophy}
& \multirow{2}{*}{500}
& LLM-only & 0.9010 & 0.1386 & 0.0044 & 0.6796 & 0.7529 & \textbf{0.8522} & 0.6041 \\
& & D2QB     & \textbf{1.5974} & \textbf{0.8806} & \textbf{0.8682} & \textbf{0.8209} & \textbf{0.9344} & 0.8038 & \textbf{0.7941} \\
\cmidrule{2-10}
& \multirow{2}{*}{1000}
& LLM-only & 0.8142 & 0.1938 & 0.0882 & 0.6956 & 0.7025 & 0.8245 & \textbf{0.9109} \\
& & D2QB     & \textbf{1.2269} & \textbf{0.8907} & \textbf{0.9098} & \textbf{0.8079} & \textbf{0.7300} & \textbf{0.8449} & 0.8327 \\
\cmidrule{2-10}
& \multirow{2}{*}{2000}
& LLM-only & 0.6408 & 0.2447 & -0.0050 & 0.6919 & \textbf{0.6270} & \textbf{0.8489} & \textbf{0.9197} \\
& & D2QB     & \textbf{0.9203} & \textbf{0.8929} & \textbf{0.9382} & \textbf{0.8102} & 0.5992 & \textbf{0.8489} & 0.8399 \\
\bottomrule
\end{tabularx}
\caption{Scaling analysis of D2QB under increasing question bank size. D2QB consistently achieves balanced knowledge allocation, strong alignment and stable question quality as the question bank size increases. While the LLM-only baseline obtains competitive KPCR by focusing on highly important knowledge points, its lower KCD, WIC and Pearson correlation reveal limited coverage and stronger knowledge concentration. D2QB therefore provides more robust knowledge planning and quality preservation under scaling scenarios.}
\label{tab:Q3-1}
\end{table*}

\begin{table*}[t]
\centering
\footnotesize
\begin{tabularx}{\linewidth}{c|c|l|ccc|c|ccc|Y}
    \toprule
    \multirow{2}{*}{\textbf{Datasets}} & \multirow{2}{*}{{\textbf{Comp.}}} & \multirow{2}{*}{\textbf{Methods}}
    & \multicolumn{3}{c|}{\textbf{Knowledge Planning}} & \multirow{2}{*}{\textbf{Alignment}$\uparrow$} & \multicolumn{3}{c|}{\textbf{Quality Preservation}} & \multirow{2}{*}{\textbf{Avg Rank}$\downarrow$} \\
    \cmidrule(lr){4-6} \cmidrule(lr){8-10}
    & & & \textbf{KCD}$\uparrow$ & \textbf{WIC}$\uparrow$ & \textbf{Pearson}$\uparrow$ & & \textbf{Diversity}$\uparrow$ & \textbf{KPCR}$\uparrow$ & \textbf{Acc}$\uparrow$ & \\
    \midrule
    \multirow{9}{*}{CS}
    & \multirow{3}{*}{2} & LLM-only & 0.9288\textsuperscript{3} & 0.1256\textsuperscript{3} & 0.0002\textsuperscript{2} & 0.7604\textsuperscript{3} & 0.9462\textsuperscript{3} & \textbf{0.8920}\textsuperscript{1} & 0.4245\textsuperscript{3} & 2.571 \\
    &  & EduAgentQG & \textbf{1.6942}\textsuperscript{1} & 0.7320\textsuperscript{2} & -0.0729\textsuperscript{3} & 0.8176\textsuperscript{2} & \textbf{0.9845}\textsuperscript{1} & 0.7417\textsuperscript{3} & 0.8458\textsuperscript{2} & 2.000 \\
    &  & D2QB & 1.5481\textsuperscript{2} & \textbf{0.8206}\textsuperscript{1} & \textbf{0.8973}\textsuperscript{1} & \textbf{0.8723}\textsuperscript{1} & 0.9829\textsuperscript{2} & 0.8785\textsuperscript{2} & \textbf{0.8583}\textsuperscript{1} & \textbf{1.429} \\
    \cmidrule{2-11}
    & \multirow{3}{*}{3} & LLM-only & 0.7697\textsuperscript{3} & 0.1398\textsuperscript{3} & -0.0324\textsuperscript{2} & 0.7558\textsuperscript{3} & 0.9189\textsuperscript{3} & 0.7887\textsuperscript{2} & \textbf{0.9242}\textsuperscript{1} & 2.429 \\
    &  & EduAgentQG & 1.8531\textsuperscript{2} & 0.7584\textsuperscript{2} & -0.0685\textsuperscript{3} & 0.8157\textsuperscript{2} & \textbf{0.9901}\textsuperscript{1} & 0.7357\textsuperscript{3} & 0.7995\textsuperscript{3} & 2.286 \\
    &  & D2QB & \textbf{2.6140}\textsuperscript{1} & \textbf{0.8124}\textsuperscript{1} & \textbf{0.8945}\textsuperscript{1} & \textbf{0.8552}\textsuperscript{1} & 0.9711\textsuperscript{2} & \textbf{0.7916}\textsuperscript{1} & 0.8061\textsuperscript{2} & \textbf{1.286} \\
    \cmidrule{2-11}
    & \multirow{3}{*}{4} & LLM-only & 0.6292\textsuperscript{3} & 0.0846\textsuperscript{3} & -0.0218\textsuperscript{2} & 0.7600\textsuperscript{3} & 0.9005\textsuperscript{3} & \textbf{0.7950}\textsuperscript{1} & \textbf{0.9354}\textsuperscript{1} & 2.286 \\
    &  & EduAgentQG & 1.9278\textsuperscript{2} & 0.7588\textsuperscript{2} & -0.0938\textsuperscript{3} & 0.8103\textsuperscript{2} & \textbf{0.9965}\textsuperscript{1} & 0.7481\textsuperscript{3} & 0.7937\textsuperscript{3} & 2.286 \\
    &  & D2QB & \textbf{3.7959}\textsuperscript{1} & \textbf{0.8186}\textsuperscript{1} & \textbf{0.8525}\textsuperscript{1} & \textbf{0.8845}\textsuperscript{1} & 0.9710\textsuperscript{2} & 0.7628\textsuperscript{2} & 0.8190\textsuperscript{2} & \textbf{1.429} \\
    \midrule
    \multirow{9}{*}{Philosophy}
    & \multirow{3}{*}{2} & LLM-only & 0.9010\textsuperscript{3} & 0.1386\textsuperscript{3} & 0.0044\textsuperscript{2} & 0.6796\textsuperscript{2} & 0.7529\textsuperscript{3} & \textbf{0.8522}\textsuperscript{1} & 0.6041\textsuperscript{3} & 2.429 \\
    &  & EduAgentQG & 1.5926\textsuperscript{2} & 0.7297\textsuperscript{2} & 0.0015\textsuperscript{3} & 0.5831\textsuperscript{3} & \textbf{0.9572}\textsuperscript{1} & 0.6620\textsuperscript{3} & \textbf{0.9262}\textsuperscript{1} & 2.143 \\
    &  & D2QB & \textbf{1.5974}\textsuperscript{1} & \textbf{0.8806}\textsuperscript{1} & \textbf{0.8682}\textsuperscript{1} & \textbf{0.8209}\textsuperscript{1} & 0.9344\textsuperscript{2} & 0.8038\textsuperscript{2} & 0.7941\textsuperscript{2} & \textbf{1.429} \\
    \cmidrule{2-11}
    & \multirow{3}{*}{3} & LLM-only & 0.8492\textsuperscript{3} & 0.0909\textsuperscript{3} & 0.0370\textsuperscript{2} & 0.6723\textsuperscript{2} & 0.7677\textsuperscript{3} & \textbf{0.7886}\textsuperscript{1} & \textbf{0.9497}\textsuperscript{1} & 2.143 \\
    &  & EduAgentQG & 1.7022\textsuperscript{2} & 0.7561\textsuperscript{2} & 0.0293\textsuperscript{3} & 0.5852\textsuperscript{3} & \textbf{0.9486}\textsuperscript{1} & 0.6685\textsuperscript{3} & 0.9408\textsuperscript{2} & 2.286 \\
    &  & D2QB & \textbf{2.6172}\textsuperscript{1} & \textbf{0.8837}\textsuperscript{1} & \textbf{0.8736}\textsuperscript{1} & \textbf{0.8513}\textsuperscript{1} & 0.8755\textsuperscript{2} & 0.7179\textsuperscript{2} & 0.7050\textsuperscript{3} & \textbf{1.571} \\
    \cmidrule{2-11}
    & \multirow{3}{*}{4} & LLM-only & 0.7211\textsuperscript{3} & 0.0843\textsuperscript{3} & 0.0218\textsuperscript{2} & 0.6793\textsuperscript{2} & 0.7366\textsuperscript{3} & \textbf{0.7696}\textsuperscript{1} & 0.9324\textsuperscript{2} & 2.286 \\
    &  & EduAgentQG & 1.8094\textsuperscript{2} & 0.7719\textsuperscript{2} & -0.0158\textsuperscript{3} & 0.5912\textsuperscript{3} & \textbf{0.9721}\textsuperscript{1} & 0.6659\textsuperscript{3} & \textbf{0.9474}\textsuperscript{1} & 2.143 \\
    &  & D2QB & \textbf{3.2722}\textsuperscript{1} & \textbf{0.8891}\textsuperscript{1} & \textbf{0.8622}\textsuperscript{1} & \textbf{0.8458}\textsuperscript{1} & 0.8893\textsuperscript{2} & 0.7497\textsuperscript{2} & 0.7032\textsuperscript{3} & \textbf{1.571} \\
    \bottomrule
    
\end{tabularx}

\caption{Scaling analysis of D2QB under increasing knowledge combination complexity. On both computer science and philosophy datasets, D2QB maintains stable knowledge planning and alignment across 2-, 3-, and 4-knowledge point combinations, while consistently preserving high question quality. Specifically, KCD rises markedly with complexity, while KPCR remains stable, demonstrating D2QB's scalability in knowledge combination complexity.}
\label{tab:Q3-2}
\end{table*}

\begin{table*}[h]
\centering
\setlength{\tabcolsep}{4pt}

\begin{tabularx}{\linewidth}{Y|l|c|Y|Y|c|c|Y|Y}
\toprule
\multirow{2}{*}{\textbf{Datasets}}
& \multirow{2}{*}{\centering\textbf{Methods}}
& \multicolumn{3}{c|}{\textbf{Knowledge Planning}}
& \multirow{2}{*}{\textbf{Alignment$\uparrow$}}
& \multicolumn{3}{c}{\textbf{Quality Preservation}} \\
\cmidrule(lr){3-5} \cmidrule(lr){7-9}
& & \textbf{KCD}$\uparrow$ & \textbf{WIC}$\uparrow$ & \textbf{Pearson}$\uparrow$ & & \textbf{Diversity}$\uparrow$ & \textbf{KPCR}$\uparrow$ & \textbf{Acc}$\uparrow$ \\
\midrule
    \multirow{3}{*}{Math}
    & w/o Analysis   & \underline{1.8278} & \textbf{0.9648} & \textbf{0.4736} & 0.9759 & \textbf{0.9069} & \textbf{0.8456} & \underline{0.8920} \\
    & w/o Allocation & 1.0057 & 0.6771 & 0.1061 & \underline{0.9774} & 0.8564 & \underline{0.8449} & 0.8690 \\
    & D2QB       & \textbf{1.8710} & \underline{0.9550} & \underline{0.4622} & \textbf{0.9898} & \underline{0.8968} & 0.8377 & \textbf{0.9156} \\
    \midrule
    \multirow{3}{*}{CS}
    & w/o Analysis   & \underline{1.4224} & 0.2013 & 0.0603 & 0.8401 & \underline{0.9812} & \textbf{0.8895} & 0.7478 \\
    & w/o Allocation & 0.9122 & \underline{0.5442} & \underline{0.1111} & \underline{0.8470} & 0.9380 & 0.8112 & \underline{0.8421} \\
    & D2QB         & \textbf{1.5481} & \textbf{0.8206} & \textbf{0.8973} & \textbf{0.8723} & \textbf{0.9829} & \underline{0.8785} & \textbf{0.8583} \\
    \midrule
    \multirow{3}{*}{Medicine}
    & w/o Analysis   & \textbf{1.8952} & 0.3185 & \underline{0.0638} & 0.9230 & \textbf{0.9793} & \underline{0.8267} & 0.8540 \\
    & w/o Allocation & 1.2457 & \underline{0.7180} & 0.0168 & \underline{0.9435} & 0.9000 & 0.8061 & \textbf{0.9209} \\
    & D2QB   & \underline{1.4759} & \textbf{1.0000} & \textbf{0.4749} & \textbf{0.9535} & \underline{0.9629} & \textbf{0.8937} & \underline{0.8892} \\
    \midrule
    \multirow{3}{*}{Philosophy}
    & w/o Analysis   & \underline{1.5236} & 0.3582 & \underline{0.1007} & 0.6738 & \textbf{0.9363} & \textbf{0.9005} & \underline{0.5062} \\
    & w/o Allocation & 1.1107 & \underline{0.6554} & 0.0444 & \textbf{0.8331} & 0.7850 & 0.7817 & 0.4528 \\
    & D2QB      & \textbf{1.5974} & \textbf{0.8806} & \textbf{0.8682} & \underline{0.8209} & \underline{0.9344} & \underline{0.8038} & \textbf{0.7941} \\
    \bottomrule
\end{tabularx}
\caption{Ablation study of personalization analysis and IRD-based knowledge selection modules. Removing request analysis degrades WIC, Pearson and pedagogical alignment, especially for open-ended scenario questions, indicating the importance of personalized requirement understanding. Removing IRD selection improves alignment but reduces knowledge coverage and allocation quality, demonstrating its role in intelligent knowledge planning.}
\label{tab:q4-1}
\end{table*}

\begin{table*}[h]
\centering
\setlength{\tabcolsep}{4pt}

\begin{tabularx}{\linewidth}{Y|l|c|Y|Y|c|c|Y|Y}
\toprule
\multirow{2}{*}{\textbf{Datasets}}
& \multirow{2}{*}{\centering\textbf{Methods}}
& \multicolumn{3}{c|}{\textbf{Knowledge Planning}}
& \multirow{2}{*}{\textbf{Alignment$\uparrow$}}
& \multicolumn{3}{c}{\textbf{Quality Preservation}} \\
\cmidrule(lr){3-5} \cmidrule(lr){7-9}
& & \textbf{KCD}$\uparrow$ & \textbf{WIC}$\uparrow$ & \textbf{Pearson}$\uparrow$ & & \textbf{Diversity}$\uparrow$ & \textbf{KPCR}$\uparrow$ & \textbf{Acc}$\uparrow$ \\
\midrule
    \multirow{4}{*}{Math}
    & w/o Memory \& Refinement & 1.8710 & 0.9550 & 0.4622 & 0.9630 & \underline{0.9166} & 0.8377 & 0.8145 \\
    & w/o Memory               & 1.8710 & 0.9550 & 0.4622 & \underline{0.9729} & \textbf{0.9210} & 0.8377 & \underline{0.8359} \\
    & w/o Refinement           & 1.8710 & 0.9550 & 0.4622 & 0.9659 & 0.9163 & 0.8377 & 0.8222 \\
    & D2QB                & 1.8710 & 0.9550 & 0.4622 & \textbf{0.9898} & 0.8968 & 0.8377 & \textbf{0.9156} \\
    \midrule
    \multirow{4}{*}{CS}
    & w/o Memory \& Refinement & 1.5481 & 0.8206 & 0.8973 & 0.8015 & 0.9838 & 0.8785 & 0.8122 \\
    & w/o Memory               & 1.5481 & 0.8206 & 0.8973 & \underline{0.8349} & \underline{0.9844} & 0.8785 & 0.7956 \\
    & w/o Refinement           & 1.5481 & 0.8206 & 0.8973 & 0.8266 & \textbf{0.9877} & 0.8785 & \underline{0.8139} \\
    & D2QB                & 1.5481 & 0.8206 & 0.8973 & \textbf{0.8723} & 0.9829 & 0.8785 & \textbf{0.8583} \\
    \midrule
    \multirow{4}{*}{Medicine}
    & w/o Memory \& Refinement & 1.4759 & 1.0000 & 0.4749 & 0.9280 & \underline{0.9738} & 0.8937 & 0.8584 \\
    & w/o Memory               & 1.4759 & 1.0000 & 0.4749 & \underline{0.9358} & 
    \underline{0.9738} & 0.8937 & 0.8510 \\
    & w/o Refinement           & 1.4759 & 1.0000 & 0.4749 & 0.9171 & \textbf{0.9753} & 0.8937 & \underline{0.8732} \\
    & D2QB                & 1.4759 & 1.0000 & 0.4749 & \textbf{0.9535} & 0.9629 & 0.8937 & \textbf{0.8892} \\
    \midrule
    \multirow{4}{*}{Philosophy}
    & w/o Memory \& Refinement & 1.5974 & 0.8806 & 0.8682 & \textbf{0.8604} & 0.9252 & 0.8038 & \underline{0.8026} \\
    & w/o Memory               & 1.5974 & 0.8806 & 0.8682 & \underline{0.8478} & 0.9307 & 0.8038 & \textbf{0.8155} \\
    & w/o Refinement           & 1.5974 & 0.8806 & 0.8682 & 0.8145 & \underline{0.9322} & 0.8038 & 0.7190 \\
    & D2QB                & 1.5974 & 0.8806 & 0.8682 & 0.8209 & \textbf{0.9344} & 0.8038 & 0.7941 \\
    \bottomrule
\end{tabularx}
\caption{Ablation study of question generation enhancement modules, including memory-guided idea generation and question refinement. All variants share identical knowledge combinations from D2QB's knowledge allocation module, yielding the same WIC, Pearson and KPCR scores. The combined modules consistently achieve robust cross-domain performance with the best balance among question diversity, alignment and correctness.}
\label{tab:q4-2}
\end{table*}

\clearpage

\clearpage

\end{document}